\documentclass[letterpaper]{article} \usepackage{aaai2027}                \usepackage[hyphens]{url}            \usepackage{graphicx}                                                            \usepackage{natbib}                  \usepackage{caption}                 
\usepackage{algorithm}
\usepackage{algorithmic}
\usepackage{newfloat}
\usepackage{listings}
\DeclareCaptionStyle{ruled}{labelfont=normalfont,labelsep=colon,strut=off} \floatstyle{ruled}
\newfloat{listing}{tb}{lst}{}
\floatname{listing}{Listing}

\usepackage{booktabs}
\usepackage{amsmath,amssymb,amsthm}
\usepackage{bm}
\usepackage{multirow}
\usepackage{enumitem}
\usepackage{subcaption}
\usepackage[table]{xcolor}
\usepackage{mdframed}
\mdfsetup{
    splittopskip=\topskip,
    splitbottomskip=\baselineskip,
    skipabove=\baselineskip,
    skipbelow=\baselineskip,
}

\usepackage{multibib}
\newcites{app}{Appendix References}

\newtheorem{theorem}{Theorem}
\newtheorem{lemma}{Lemma}
\newtheorem{proposition}{Proposition}

\definecolor{myblue}{rgb}{0.902, 0.941, 0.996}
\definecolor{myred}{rgb}{0.973, 0.898, 0.843}
\definecolor{myblend}{rgb}{0.938, 0.920, 0.920}
\definecolor{myyellow}{rgb}{0.992, 0.953, 0.816}
\definecolor{mygrey}{rgb}{0.95, 0.95, 0.95}

\title{Unleashing SNNs for Object Detection with Time-Modulated Neuron and Dual-Stream Spiking Attention}

\author{
    Jianshu Zhang\textsuperscript{\rm 1,2},
    Yuji Ren\textsuperscript{\rm 1},
    Wei Huang\textsuperscript{\rm 3},
    Xinzhe Yuan\textsuperscript{\rm 2,4},\\
    Zhuo Chen\textsuperscript{\rm 1},
    Nanyang Ye\textsuperscript{\rm 1,2}\thanks{Corresponding authors.},
    Qinying Gu\textsuperscript{\rm 2}\footnotemark[1]
}
\affiliations{
    \textsuperscript{\rm 1}Shanghai Jiao Tong University\quad
    \textsuperscript{\rm 2}Shanghai Artificial Intelligence Laboratory\\
    \textsuperscript{\rm 3}Tsinghua University\quad
    \textsuperscript{\rm 4}Harbin Institute of Technology\\
    jianshuzhang@sjtu.edu.cn, ynylincoln@sjtu.edu.cn, guqinying@pjlab.org.cn
}

\begin{document}

\maketitle

\begin{abstract}
Brain-inspired Spiking Neural Networks (SNNs) offer remarkable energy efficiency but still lag behind Artificial Neural Networks (ANNs) in fundamental tasks like object detection, primarily due to the precision bottleneck and limited spatial modeling. To narrow this gap, we propose \textbf{SpikeDet}, a fully spiking object detector that redefines both the microscopic neuron model and macroscopic attention mechanism. At its core, the bio-inspired \textbf{TM-LIF} neuron, with time-modulated membrane dynamics, enhances representational precision and achieves finer input pattern recognition, while maintaining computational efficiency. Building upon this, the proposed \textbf{Dual-Stream Spiking Attention} employs a QV-only design that integrates GlobalMixer and LocalAmplifier modules, facilitating effective spatial semantic modeling with linear complexity. Together, these innovations empower SpikeDet to achieve the state-of-the-art performance across multiple object detection benchmarks with minimal energy consumption. On the widely used COCO dataset, SpikeDet achieves \textbf{68.3\% mAP@50} and \textbf{51.9\% mAP@50:95}, setting a new milestone in SNN-based detection and even surpassing several popular ANN models. Extensive ablation studies and evaluations across additional vision tasks further validate the effectiveness and generality of our approach.

\end{abstract}

\begin{links}
    \link{Code}{https://github.com/JianScript/SpikeDet_AAAI27}
\end{links}

\section{Introduction}

\begin{figure}[t]
    \centering
    \includegraphics[width=\linewidth]{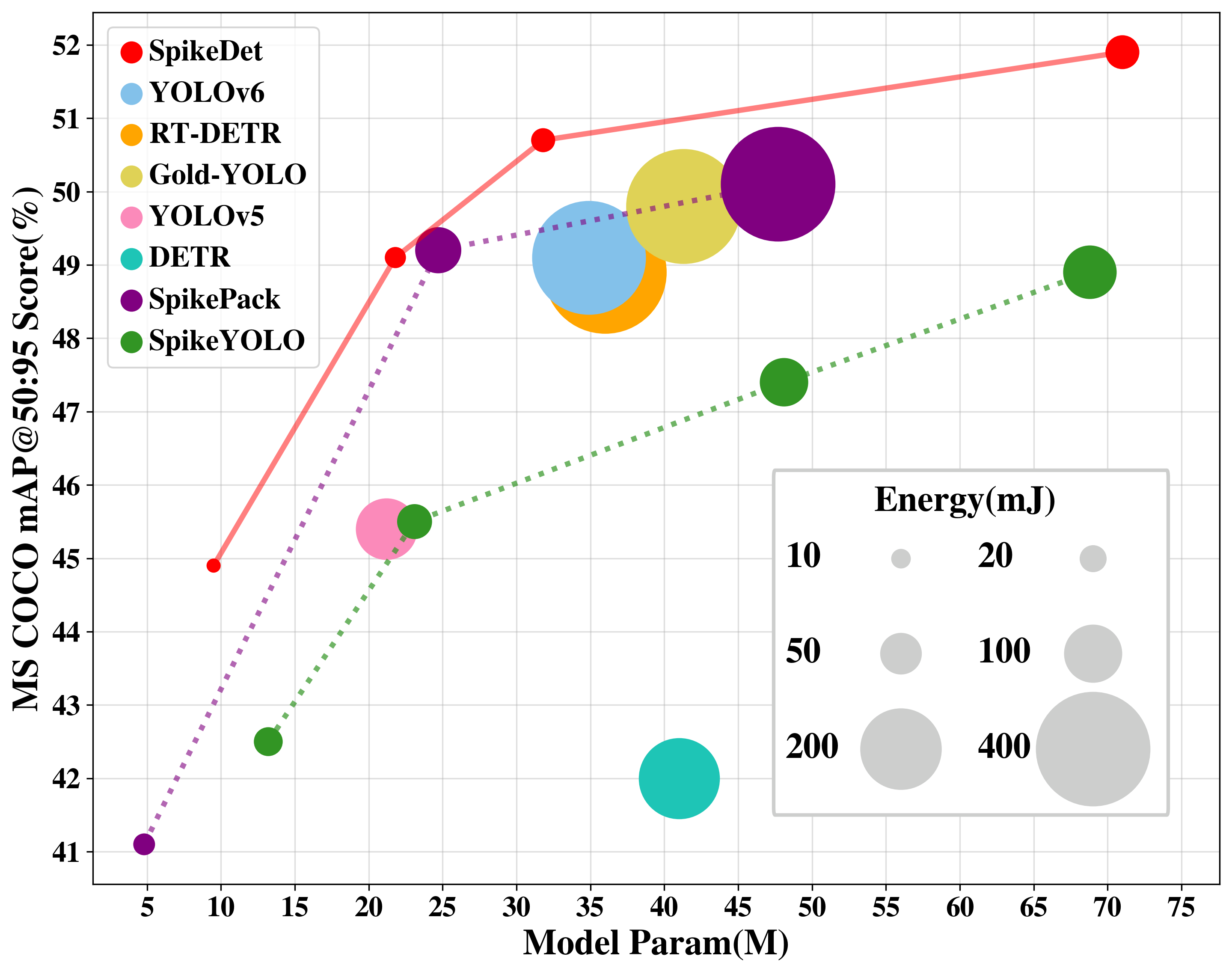}
    \caption{SpikeDet vs.\ typical object detection models on COCO. SpikeDet achieves SOTA performance among SNNs, surpasses ANNs with superior energy efficiency.}
    \label{fig:prediction}
\end{figure}

Spiking Neural Networks (SNNs), regarded as the third generation of neural networks, utilize biologically plausible spiking neurons to process information encoded in spatially and temporally distributed spikes. In contrast to artificial neurons, spiking neurons remain mostly inactive and perform computations only when triggered by sparse spikes. This event-driven paradigm significantly enhances energy efficiency, rendering SNNs particularly promising for deployment in real-world applications.

Object detection is a central task in computer vision with applications in autonomous driving, robotics, surveillance, and medical imaging. Unlike image classification, object detection must identify multiple object instances within an image and accurately localize them through bounding boxes. Both tasks demand greater representational capacity, numerical precision, and global spatial reasoning.

Despite their efficiency, SNNs still underperform Artificial Neural Networks (ANNs) in object detection, limiting their practical utility. The gap stems from two key factors: (1) \textit{Precision bottleneck.} Unlike ANNs that exploit continuous activations, SNNs convey information via discrete spike sequences. Most existing SNN models operate on Leaky Integrate-and-Fire (LIF) neurons, repeating the identical behavior across timesteps and relying on spike counts to approximate continuous activations \cite{yao2025scaling}. Such a coarse coding scheme is especially detrimental in object detection which demands fine-grained regression.
(2) \textit{Limited spatial modeling.} Current SNN detectors, such as SpikeYOLO \cite{luo2024integer} and MSD \cite{li2025brain}, rely on convolutional backbones for efficiency, which limits the receptive fields and hinders their ability to understand complex scenes. While the widely adopted self-attention could help, existing spiking attention modules compatible with SNNs either incur prohibitive overhead or offer insufficient semantic reasoning capabilities \cite{zhou2024qkformer}.

To address these challenges and promote the practical application of SNNs in object detection, we propose a fully spiking object detector---\textit{SpikeDet}, which introduces innovations at both the microscopic level of spiking neurons and the macroscopic level of attention modules.

At the core of our framework is the \textit{Time-Modulated LIF (TM-LIF)} neuron, which extends standard LIF dynamics with time-dependent membrane behavior, inspired by temporal synaptic integration in hippocampal neurons \cite{harris2002spike}. Unlike vanilla LIF neurons that treat spikes uniformly, TM-LIF assigns varying weights to spikes depending on their timing, yielding a more biologically grounded and precise coding scheme. This expands the representational capacity of SNNs and supports the precision needed for regression tasks such as bounding box localization. Meanwhile, the temporal weights are chosen as powers of two, allowing efficient bit-shift implementations that preserve the low-power nature of SNNs while enhancing their expressivity.

To complement this temporal precision with strong spatial reasoning, we introduce the \textit{Dual-Stream Spiking Attention (DSSA)}. DSSA removes costly matrix multiplications with a query--value (QV)-only design, and uses two coordinated streams---\textit{GlobalMixer} and \textit{LocalAmplifier}---to capture global structure and enhance local details. This design enables long-range feature fusion with linear complexity and stable optimization when combined with TM-LIF.

The proposed \textit{SpikeDet} model achieves the state-of-the-art performance on multiple object detection benchmarks including COCO, Gen1, NWPU, and SSDD. As illustrated in Figure~\ref{fig:prediction}, it yields favorable parameter--accuracy trade-offs over leading SNNs, surpasses representative ANNs, reduces energy consumption, and demonstrates robust generalization. Extensive experiments on classification and segmentation further indicate its broad applicability. Our main contributions are as follows:

\begin{enumerate}[label=\arabic*), leftmargin=*]

\item We propose \textit{TM-LIF} neuron with biologically inspired time-modulated dynamics and power-of-two temporal weights, which enables better representational capacities justified both by theoretical analysis and empirical experiments while retaining computational efficiency.

\item We introduce \textit{DSSA}, a QV-only attention mechanism that replaces costly matrix multiplications and couples \textit{GlobalMixer} with \textit{LocalAmplifier} for efficient global--local spatial modeling with linear complexity.

\item We integrate these designs into \textit{SpikeDet}, a spiking detector that achieves SOTA performance across various detection domains. SpikeDet attains \textbf{68.3\% mAP@50} and \textbf{51.9\% mAP@50:95} on COCO, surpassing the previous best directly trained SNN by \textbf{+2.1\%} and \textbf{+3.0\%}, respectively, while consuming only \textbf{32.4 mJ}---less than \textbf{9\%} of YOLOv6 and RT-DETR's energy usage.

\end{enumerate}

\section{Related Work}

\textbf{Spiking Neural Networks} employ biologically plausible spiking neurons, enabling event-driven computation with high energy efficiency. However, representing information through binary spike sequences rather than continuous activations leads to significant information loss, limiting the representational power of SNNs. Current efforts to build high-performance SNNs follow two main directions: (1) ANN-to-SNN conversion \cite{deng2021optimal}, which approximates ANN activations by spike rates but suffers from high latency and limited adaptability, and (2) direct training with surrogate gradients and spatio-temporal backpropagation \cite{wu2018spatio}, which supports low-latency, end-to-end optimization. To reduce precision loss from discretizing membrane potentials, recent studies adopt integer-valued activations during training and map them to spike counts at inference \cite{luo2024integer}. However, these approaches mostly rely on vanilla LIF neurons, which applies identical dynamics across all timesteps and underutilizes the expressive potential of spike sequences. This raises a natural question: \textit{why not endow neurons with time-modulated dynamics?}

\textbf{Object Detection} demands precise spatial reasoning and continuous-valued regression, which remain challenging for SNNs. While artificial neural network (ANN) detectors have evolved from two-stage frameworks \cite{girshick2014rich} to real-time, one-stage models such as YOLO \cite{redmon2016you} and more recent transformer-based architectures like DETR \cite{carion2020end}, SNN detectors have historically lagged. Early SNN detectors \cite{kim2020towards} performed poorly, while recent models such as SpikeYOLO \cite{luo2024integer} improved accuracy via integer-valued training, and SpikePack \cite{shen2025spikepack} achieved competitive results through ANN-to-SNN conversion but at prohibitive energy cost. However, SNN detectors typically adopt convolutional backbones with limited receptive fields, thus struggling to model long-range semantic dependencies. Meanwhile, their neuronal dynamics remain coarse---representations based on monotonous behavior and simple summation constrain expressiveness, posing challenges for dense regression tasks like object detection.

\textbf{Attention Mechanisms} have proven effective in ANN-based vision models, facilitating global context modeling \cite{dosovitskiy2020image}. However, despite some efforts to incorporate self-attention into object detection \cite{tian2025yolov12}, most architectures still depend on CNNs due to the quadratic computational cost of self-attention \cite{li2023yolov6}. Recently, attention has also been explored in SNNs.
Methods, like SDSA-3 \cite{yao2024spikedriven}, mimic vanilla self-attention by relying on matrix multiplication, while other approaches (e.g., SSA, SDSA) simplify it through element-wise operations or summation \cite{yao2024spikedriven}. However, these modules suffer from either high computational complexity or limited feature mixing. Thus, designing an effective attention mechanism tailored for SNN detection remains an open challenge.

\begin{figure*}[t]
    \centering
    \begin{minipage}[b]{0.63\textwidth}
        \centering
        \includegraphics[width=\linewidth]{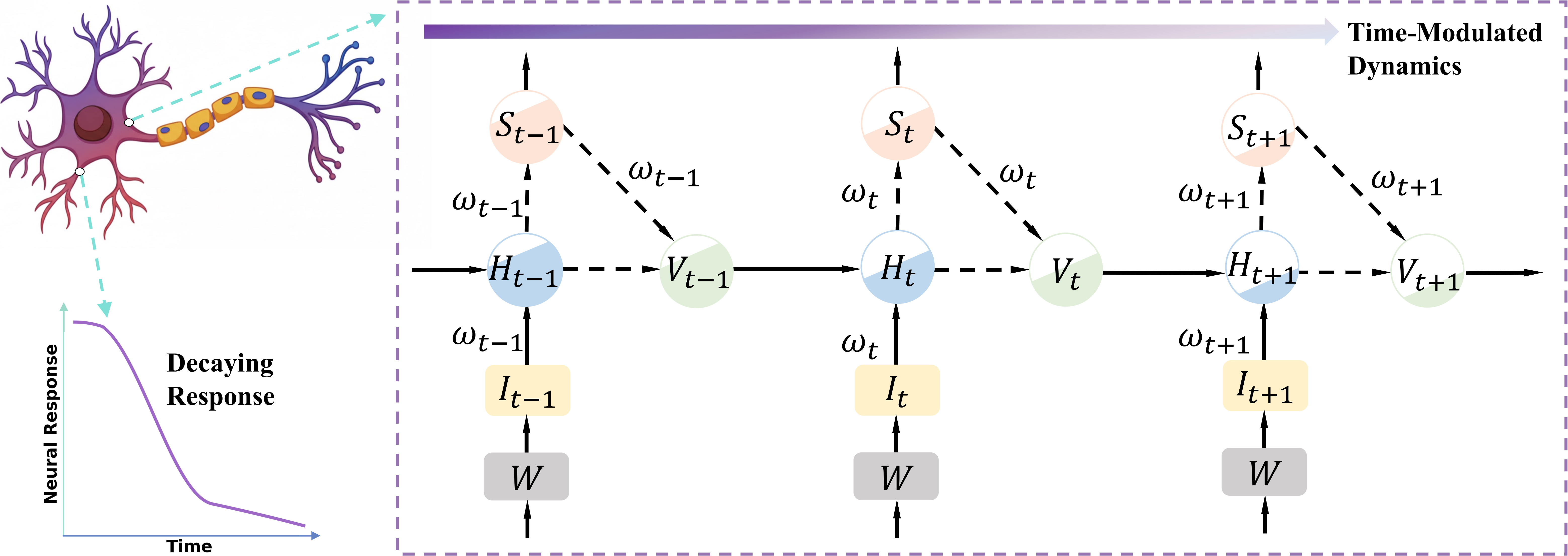}
        \captionof{figure}{Time-Modulated LIF neuron. To capture the temporal shift of synaptic strength between hippocampal neurons, we extend the traditional LIF neuron model by integrating time-modulated dynamics, modulated by a time-decaying weight $\omega_t$.}
        \label{fig:neuron}
    \end{minipage}
    \hfill
    \begin{minipage}[b]{0.33\textwidth}
        \centering
        \includegraphics[width=\linewidth]{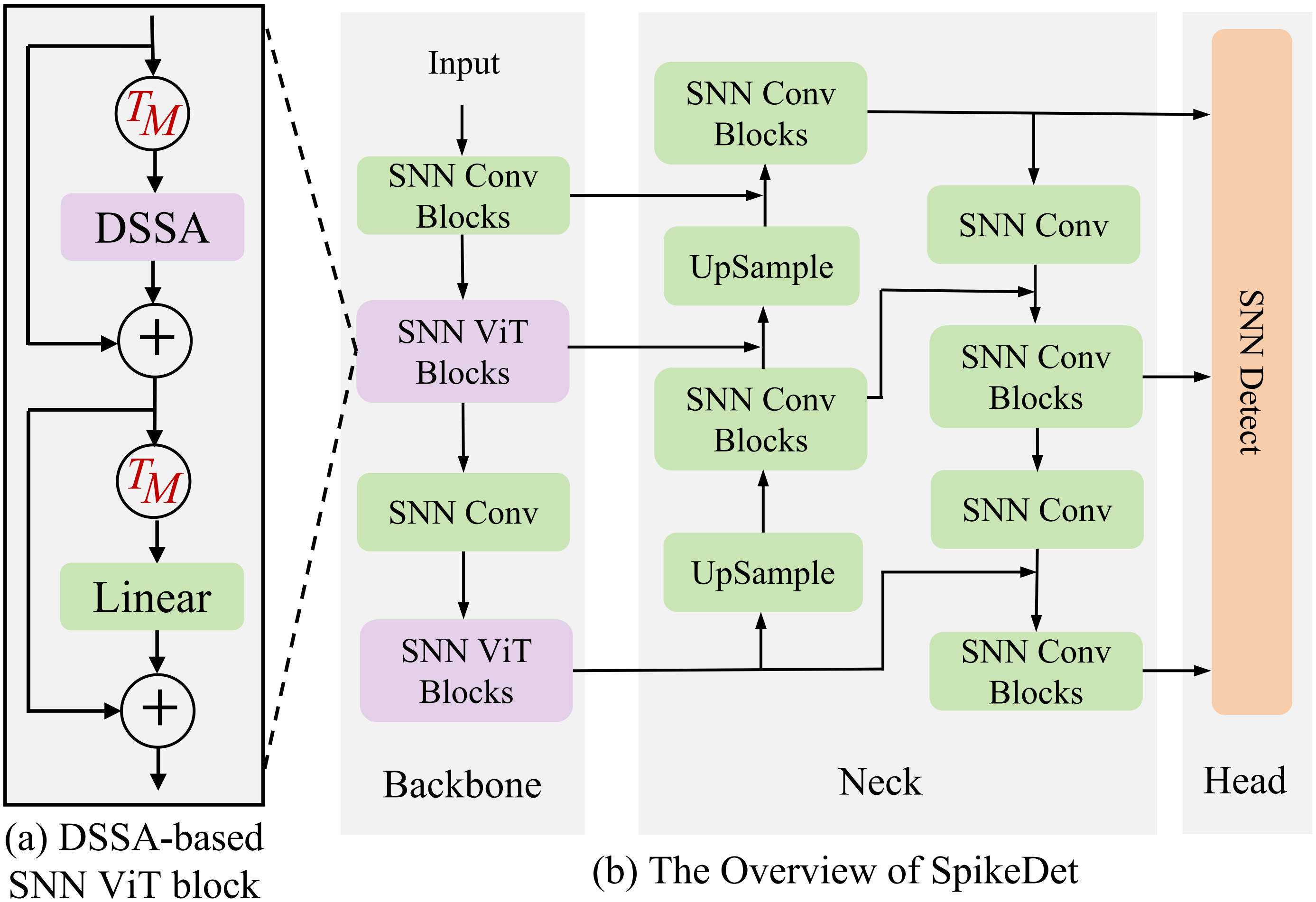}
        \captionof{figure}{The overall architecture of SpikeDet, based on our TM-LIF neurons and the DSSA module, with the macro architecture inherited from YOLOv12.}
        \label{fig:arc}
    \end{minipage}
\end{figure*}

\section{Preliminary}

\textbf{LIF.}
SNNs exhibit spatio-temporal dynamic properties via biologically inspired spiking neurons, among which the Leaky Integrate-and-Fire (LIF) neuron is the most frequently adopted. At each timestep $t$, LIF neuron repeats the identical dynamics, formally defined as:
\begin{equation}
\begin{split}
    V_t &= \beta H_{t-1}+I_t\ , \\
S_t &= \Theta(V_t-V_{th})\ , \\
H_t &=V_t-V_{th}\cdot S_t\ .
\end{split}
\end{equation}
The membrane potential $V_t$ integrates spatial input $I_t$ and temporal input $\beta H_{t-1}$, where $H_{t-1}$ is the previous membrane potential and $\beta$ is the decay factor. The Heaviside step function $\Theta(x)$ outputs $1$ when $x > 0$ and $0$ otherwise. The neuron emits a spike $S_t = 1$ and the residual membrane potential $H_t$ is reduced by $V_{th}$ if $V_t$ exceeds the firing threshold $V_{th}$, else $H_t$ remains equal to $V_t$.

\textbf{Self-Attention Mechanism.}
For the input $X\in \mathbb{R}^{N \times D}$, where $N$ is the token count and $D$ is the embedding dimension, vanilla self-attention (VSA) is formulated as:
\begin{equation}
\begin{split}
    & Q = XW_Q,\quad K = XW_K,\quad V = XW_V, \\
    & \mathrm{VSA}(Q,K,V)=\mathrm{softmax}(\frac{QK^\mathrm{T}}{\sqrt{D}})V\ .
\end{split}
\end{equation}
However, the reliance on floating-point matrix multiplications and exponential operations in $\mathrm{softmax}$ undermines the spike-driven characteristics of SNNs \cite{yao2024spikedriven,zhou2024qkformer}. Moreover, VSA's $O(N^2D)$ quadratic complexity proves impractical for resource-constrained object detection and contradicts the goal of energy efficiency in SNNs.

\begin{figure*}[t]
    \centering
    \includegraphics[width=0.9\textwidth]{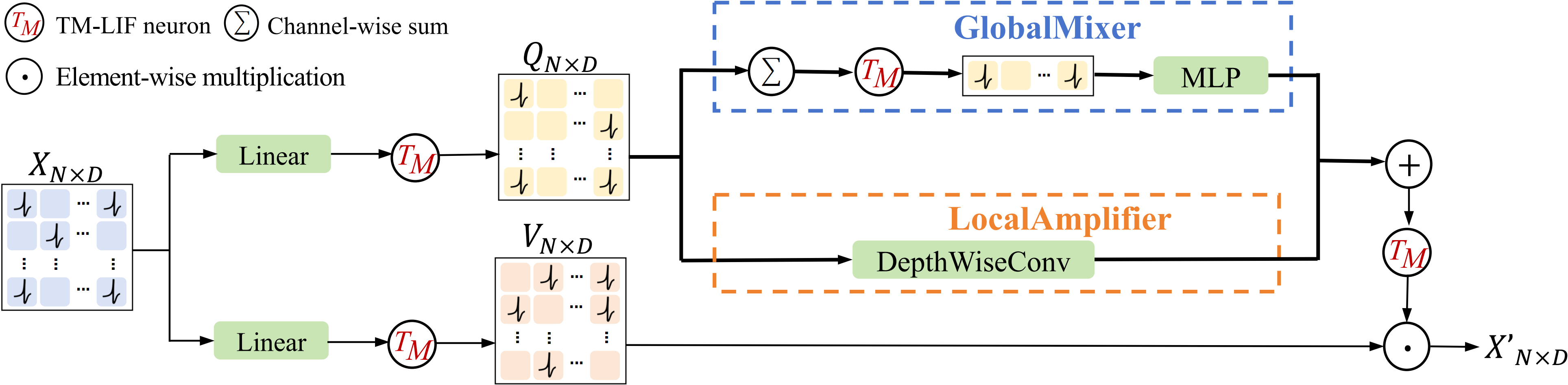}
    \caption{Dual-Stream Spiking Attention. Built on TM-LIF neurons, DSSA removes the Key branch and matrix multiplication, and fuses features through complementary global and local streams.}
    \label{fig:s_attn}
\end{figure*}

\section{Method}

Our proposed SpikeDet model addresses the performance degradation of SNNs in object detection through co-designs at both the neuron and network module levels. We first introduce the highly expressive TM-LIF spiking neuron as the core component of our framework. Next, we introduce the Dual-Stream Spiking Attention module, which enhances both global and local semantic modeling while maintaining compatibility with TM-LIF.

\subsection{Time-Modulated Spiking Neuron}
\label{sec:neuron}

\textbf{Limitations of Vanilla LIF.}
Traditional LIF neurons apply identical dynamics across the entire time window and assign equal importance to spikes at each timestep. As a result, synaptic strength is encoded simply by counting spikes over $T$ steps, i.e., $\sum_{t=1}^TS_t$, yielding at most $T+1$ discrete levels. Such a coarse representation introduces a precision bottleneck, rendering it inadequate for dense regression tasks like object detection.

\textbf{Biological Motivation.}
Temporally weighted synaptic integration is widely observed in biological systems---for example, in hippocampal neurons \cite{harris2002spike}---where the influence of a presynaptic spike depends on its timing and local context, producing postsynaptic responses of nonuniform magnitude. Prior works \cite{harris2002spike,deperrois2020short} further show that dendritic connection strength decays with spike timing over the short term. Inspired by these findings, we introduce the \textit{TM-LIF} neuron, which augments the standard LIF model with time-modulated dynamics, yielding more biologically faithful temporal behavior.

\textbf{Mathematical Formulation.}
Mathematically, we incorporate a time-decaying weight $\omega_t= 2^{T-t}$ ($t=1,\dots,T$) in the TM-LIF neuron during both the charging and discharging phases (Figure~\ref{fig:neuron}). This formulation underscores that earlier spikes trigger stronger response and adaptation:
\begin{equation}
\begin{split}
\label{our_neuron}
V_t &= \beta H_{t-1}+I_t \cdot \omega_t\ , \\
\ S_t &= \Theta(V_t-V_{th} \cdot \omega_t)\ , \\
\ H_t&=V_t-V_{th}\cdot S_t \cdot \omega_t\ .
\end{split}
\end{equation}
Since $\omega_t$ is a power of two, multiplication can be implemented as a bit-shift, ensuring compatibility and efficient deployment on neuromorphic chips \cite{kim2018weightedSpikes, zhang2020efficient}. TM-LIF enables a finer-grained connection strength $\sum_{t=1}^T\omega_tS_t$, which expands the representational range of the spike sequence to $2^T$ distinct values and substantially improves encoding precision compared to vanilla LIF neurons. TM-LIF thus bridges biologically inspired coding with the precision and efficiency needed for regression.

\textbf{Representational Capacity.} We investigate TM-LIF's representational advantage through neuron-level comparisons of coding capacity and input discrimination.

Regarding coding capacity, as previously discussed, TM-LIF can convey information using $2^T$ distinct values through the spike sequence $S_1, S_2, \dots, S_T$, whereas vanilla LIF neurons can only encode $T+1$ distinct values. This leads to a significant improvement in representational precision.

To compare input discrimination, we use the criterion of input-space partitioning capacity~\citep{pascanu2013number}. An SNN can be interpreted as a piecewise function, and a greater number of partitions facilitates finer segmentation, which in turn indicates a stronger capacity for function approximation. The following theorem characterizes how this capacity scales with the time window.

\begin{theorem}
\label{thm:tm_capacity}
\label{theo:partition}
Consider a neuron driven by $I_t=w^\top x+b$, $w\ne0$, over $T$ timesteps.
Let $P_{\mathrm{LIF}}(T)$ and $P_{\mathrm{TM}}(T)$ denote the maximum
numbers of input regions with nonempty interior inducing distinct spike
sequences, over decay factors $\beta\in[0,1]$ and input-independent
initial potentials. Then
\[
P_{\mathrm{LIF}}(T)\le 1+\frac{T(T+1)}{2},\qquad
P_{\mathrm{TM}}(T)=\Theta\!\left(\frac{2^T}{T}\right).
\]
TM-LIF attains this asymptotic order at $\beta=1$, $H_0=0$.
\end{theorem}

\noindent\textit{Remark.}
Time modulation enables exponential rather than quadratic growth in input partitions through spike timing. This advantage enables finer input discrimination and enhanced function approximation, which is especially valuable for regression tasks such as bounding box localization. Appendix~\ref{app:tm_expressivity} provides the complete proof
and extends the comparison to layers with fixed width and input dimension.

\begin{table*}[t]
\small
\centering
\setlength{\tabcolsep}{10pt}

\begin{tabular}{l l llll}
\toprule
Type & Model & Param(M) & Energy(mJ) & mAP@50(\%) & mAP@50:95(\%) \\
\midrule
\multirow{7}{*}{ANN}
  & DETR~\citep{carion2020end}& 41.0 & 197.8 & 62.4 & 42.0 \\
  & YOLOv5~\citep{jocher2020ultralytics} & 21.2 & 112.5 & 64.1 & 45.4 \\
  & RT-DETR~\citep{zhao2024rtdetrs} & 36.0 & 460.0 & 66.8 & 48.9 \\
  & YOLOv6~\citep{li2023yolov6} & 34.9 & 394.7 & 66.1 & 49.1 \\
  & Gold-YOLO~\citep{wang2024gold} & 41.3 & 402.5 & 67.0 & 49.8 \\
  & YOLOv12-S (FP32) & 9.3 & - & 64.5 & 47.7 \\
  & YOLOv12-S (W32A8 QAT) & 9.3 & 60.2 & 60.2 & 44.2 \\
\midrule
\multirow{3}{*}{ANN2SNN}
  & Spiking-Yolo~\citep{kim2020spiking}& 10.2 & - & - & 25.7 \\
  & Spike Calib~\citep{li2022spike} & 17.1 & - & 45.4 & - \\
  & SpikePack~\citep{shen2025spikepack} & 47.7 & 400.7 & 67.9 & 50.1 \\
\midrule
\multirow{10}{*}{\shortstack{Directly\\\\Trained\\\\SNN}}
  & EMS-Res-SNN~\citep{su2023deep}& 26.9 & 29.0 & 50.1 & 30.1 \\
  & Meta-SDT-B~\citep{zhang2025spatialtemporal} & 37 & - & 48.9 & 25.8 \\
  & Ensemble SNN~\citep{ding2025rethinking} & 13.2 & - & 54.0 & 38.4 \\
  & SpikingYOLOX~\citep{miao2025spikingyolox}& 7.8 & - & 56.7 & 37.1 \\
  & E-Spikeformer~\citep{yao2025scaling} & 38.7 & 119.5 & 58.8 & - \\
  & SpikeYOLO~\citep{luo2024integer} & 68.8 & 84.2 & 66.2 & 48.9 \\
  & \textbf{SpikeDet-S (Ours)} & 9.5 & 4.8 & 61.0 & 44.9 \\
  & \textbf{SpikeDet-M (Ours)} & 21.8 &11.8&65.5 &49.1\\
  & \textbf{SpikeDet-L (Ours)} &31.8 &15.6 &67.2 &50.7 \\
  & \textbf{SpikeDet-X (Ours)} &71.0&32.4 &\textbf{68.3 (+2.1)} &\textbf{51.9 (+3.0)} \\
\bottomrule
\end{tabular}
\caption{Performance of object detection on COCO val2017. ``-'' indicates that the corresponding metric is unavailable.}
\label{tab:coco_results}
\end{table*}

\textbf{Training Stage.}
In order to lower temporal redundancy and accelerate the training phase, we utilize the multi-bit training method used in prior SNN studies \cite{luo2024integer,qiu2025quantized}, which merges several timesteps into one step and allows integer-valued spike while training. To ensure the differentiability of the network, straight-through estimator(STE) are applied for the integer-valued activation function. When inference, the integer values are restored into 0/1 spike sequences via extending virtual timesteps.

\textbf{Inference Stage.}
During inference, TM-LIF neuron operates as in Eq.~\ref{our_neuron}. Each neuron in layer $l-1$ emits a binary spike $S_t^{l-1} \in \{0, 1\}$ at each timestep, and the input to layer $l$ is computed with the synaptic weight matrix $W^l$ between two layers:
\begin{equation}
 W^l \cdot I^l_t = ( W^l \cdot S_t^{l-1}) \cdot \omega_t
\end{equation}
The inference result is mathematically consistent with training: the weighted sum of spikes ($\sum_{t=1}^T S_t^{l-1} \cdot \omega_t$) reconstructs the same integer value represented by the training activation, ensuring that model performance is preserved when transitioning from training to deployment.

Importantly, during inference, since $S_t^{l-1}$ is binary, the matrix multiplication $W^l \cdot S_t^{l-1}$ simplifies to sparse masking and accumulation operations, where only a few 1-valued spikes trigger the reading and accumulation of the corresponding weights. Furthermore, since $\omega_t = 2^{T-t}$, the multiplication by $\omega_t$ can be replaced with a lightweight bit-shift, i.e., $x \cdot \omega_t =x \ll(T-t)$. This leads to an efficient inference process in which expensive multiply-accumulate (MAC) operations are replaced by few masking and accumulate (AC) operations, preserving the low-power characteristic.

Additionally, we provide an adder-only Verilog implementation of the TM-LIF neuron in Appendix~\ref{appendix:verilog}. By relying on accumulation, bit-shift operations, and sparse events, TM-LIF is compatible with event-driven neuromorphic hardware \cite{davies2018loihi,kim2018weightedSpikes,zhang2020efficient}. We further validate this compatibility in Intel's official Loihi SDK, Lava, by implementing TM-LIF as a native process, verifying its correctness, and comparing its neuron-level energy with a LIF baseline. Appendix~\ref{appendix:lava} demonstrates that TM-LIF achieves a $2.2\times$ energy reduction at equal latency.

\subsection{Dual-Stream Spiking Attention}
\label{sec:attn}

To enhance the spatial modeling capacity of SNN detectors and improve computational efficiency, we design a Dual-Stream Spiking Attention, which enables effective global--local feature fusion and maintains stable optimization when combined with TM-LIF neuron.

\textbf{Eliminate Matrix Multiplication.}
Vanilla self-attention relies on successive matrix multiplications. However, with TM-LIF neurons, such intensive operations yield values beyond the encoding range, leading to approximation errors and training instability. To address this while boosting efficiency, we replace matrix multiplications with element-wise operations.

\textbf{QV-only Design.}
We propose a QV-only design that removes the Key branch. This is driven by the fact that QK interactions struggle to measure similarity under sparse, spike-coded activations and tend to amplify noise at low timesteps \cite{wang2025spiking,xiao2025rethinking}. Instead of computing QK relevance, we directly construct the attention map from Q using a global-local fusion scheme.

\textbf{Global-Local Fusion.}
Existing spiking attention modules \cite{zhou2024qkformer,yao2023sdtv1,wang2025spiking} have primarily relied on element-wise operations that usually fuse features along either the token or the embedding dimension, but rarely both. This limits their ability to capture long-range dependencies under low firing rates or short windows. Inspired by human vision---where saccades provide a global view and fixations allow detailed local analysis \cite{deubel1996saccade}---as depicted in Figure~\ref{fig:s_attn}, we design two complementary components:
\begin{equation}
\begin{split}
\text{GlobalMixer}(Q) &= \text{MLP}\left(\text{TM}\left(\sum\nolimits_{c} Q\right)\right)\ \\
\text{LocalAmplifier}(Q) &= \text{DepthWiseConv}(Q)
\end{split}
\end{equation}
Here, TM denotes the TM-LIF neuron. GlobalMixer aggregates token-level information through channel summation and then applies a lightweight MLP to capture inter-channel interactions. LocalAmplifier focuses on spatial locality via depthwise convolution without cross-channel mixing. Together, they enable balanced global and local feature modeling with linear complexity.

\textbf{Formal Definition of DSSA.}
Given the binary input feature $X \in \{0,1\}^{N \times D}$, DSSA operates as follows:
\begin{equation}
\begin{split}
Q = \text{TM}(\text{BN}(X W_Q))\ &, \ \ V = \text{TM}(\text{BN}(X W_V))\\
Attn = \text{GlobalMixer}(Q) &+ \text{LocalAmplifier}(Q)\ \\
X' = \text{TM}&(Attn) \odot V
\end{split}
\end{equation}

\textbf{Linear Complexity and Practical Benefits.}
DSSA achieves linear complexity $O(ND)$ with respect to both token and channel dimensions and avoids floating-point multiplications. This complexity refers to the attention core, excluding feature projections. DSSA operates on event-driven accumulations and bit-shift computations, ensuring stable training and leveraging TM-LIF's performance benefits. A more detailed formulation and complexity analysis are provided in Appendix~\ref{appendix:attention}.
In Section~\ref{sec:exp_ablation}, we conduct a quantitative and qualitative comparison of DSSA with other SNN attention mechanisms, showing that our design achieves superior performance through efficient global and local fusion.

\begin{table*}[t]
\centering
\small

\setlength{\tabcolsep}{6pt}

\begin{tabular}{lllllll}
    \toprule
    \multirow{2}{*}{Type} & \multirow{2}{*}{Model} & \multirow{2}{*}{Param(M)} & \multicolumn{2}{c}{NWPU} & \multicolumn{2}{c}{SSDD} \\
    \cmidrule(lr){4-5} \cmidrule(lr){6-7}
    & & & mAP@50(\%) & mAP@50:95(\%) & mAP@50(\%) & mAP@50:95(\%) \\
    \midrule
    \multirow{2}{*}{ANN}
        & YOLOv3~\cite{redmon2018yolov3} & 58.7 & 82.6 & 52.1 & 88.6 & 44.3 \\
        & YOLOv5-Swin~\cite{liu2021swin} & 13.4 & 89.8 & 53.9 & 94.0 & 57.9 \\
        & $CS^n$Net~\cite{chen2023cs} & 12.2 & 90.4 & 55.4 & 97.1 & 64.9 \\
    \cmidrule(lr){1-7}
    \multirow{3}{*}{SNN}
        & EMS-YOLO~\cite{su2023deep} & 14.4 & 87.9 & - & 95.1 & - \\
        & SNN-ViT-YOLO~\cite{wang2025spiking} & 53.7 & 89.4 & - & 97.0 & - \\
        & \textbf{SpikeDet (Ours)} & 21.8 & \textbf{90.5} & \textbf{59.3} & \textbf{98.5} & \textbf{75.5} \\
    \bottomrule
\end{tabular}
\caption{Performance of object detection on NWPU and SSDD.}
\label{tab:remote_sense_dataset}
\end{table*}

\section{Experiments}

To thoroughly assess our approach, we incorporate the TM-LIF neuron and Dual-Stream Spiking Attention (DSSA) module into the macro architecture of YOLOv12 \cite{tian2025yolov12}, forming the SpikeDet model, as shown in Figure~\ref{fig:arc}. We evaluate SpikeDet on various object detection benchmarks, including the frame-based COCO2017 dataset, the event-based Gen1 dataset \cite{de2020large}, and two remote-sensing datasets: NWPU \cite{cheng2017remote} and SSDD \cite{wang2019sar}. Detailed descriptions of all datasets are provided in Appendix~\ref{appendix:datasets}.

\subsection{Experimental Setup}
\label{sec:exp_setup}

Our models are primarily trained on 8 NVIDIA RTX 4090 GPUs. We follow the training configuration of YOLOv12 \cite{tian2025yolov12}, utilizing the SGD optimizer with a learning rate of 0.01 and a timestep setting of $T=8$. Additional training details can be found in Appendix~\ref{appendix:setup}.

For object detection evaluation, we report the mAP (mean Average Precision) at IoU=0.5 (mAP@50), the average mAP over IoU thresholds from 0.5 to 0.95 (mAP@50:95).

For energy consumption analysis, we adopt the standard protocol widely used in the SNN literature \cite{ yao_attention_Pami, yin2021accurate, luo2024integer}. The energy cost of ANNs is calculated as the number of floating-point operations (FLOPs) multiplied by the energy per Multiply-Accumulate operation ($E_{\mathrm{MAC}} = 4.6\mathrm{pJ}$), while that of SNNs is derived by multiplying the FLOPs by the energy per Accumulate operation ($E_{\mathrm{AC}} = 0.9\mathrm{pJ}$) and then scaling the result by the average firing rate \cite{horowitz20141}. Additional computational details are provided in Appendix~\ref{appendix:energy}.

\subsection{COCO Object Detection}
We train SpikeDet models of various sizes (S, M, L, X) on the COCO dataset. As detailed in Table~\ref{tab:coco_results}, SpikeDet achieves the state-of-the-art performance among SNN-based detectors, with an \textbf{mAP@50 of 68.3\%} and \textbf{mAP@50:95 of 51.9\%}, surpassing the previous best directly trained SNN by \textbf{+2.1\%} and \textbf{+3.0\%} respectively. Compared to the best ANN2SNN detector---SpikePack, SpikeDet attains higher accuracy while consuming only \textbf{32.4 mJ}---just \textbf{8.1\%} of SpikePack's energy usage. This improvement in efficiency stems from TM-LIF's ability to convey more information using fewer timesteps, resulting in sparse firing and only 6.0\% of the energy required by the corresponding ANN. Notably, SpikeDet-L outperforms YOLOv6 and RT-DETR, two widely used ANN-based detectors, with a comparable number of parameters and less than \textbf{4\%} of their energy consumption. This significantly narrows the performance gap between SNNs and ANNs in object detection, highlighting the strong potential of SNNs for practical deployment.

\begin{table}[h]
\small
\centering
\setlength{\tabcolsep}{2pt}

\begin{tabular}{l l l l}
    \toprule
    Model & Param(M) & mAP$_{50}$ & mAP$_{50:95}$ \\
    \midrule
    RRC-Events~\cite{chen2018pseudo} (ANN) & \textgreater 100 & - & 30.7 \\
    RED~\cite{perot2020learning} (ANN) & 24.1 & - & 40.0 \\
    \midrule
    SpikeFPN~\cite{zhang2024automotive} & 22 & 47.7 & 22.3 \\
    SpikingViT~\cite{yu2024spikingvit} & 21.5 & 61.6 & 39.4 \\
    MSD~\cite{li2025brain} & 7.8 & 66.3 & 38.9 \\
    EAS-SNN~\cite{wang2024eas} & 25.3 & \textbf{69.9} & 37.5 \\
    \textbf{SpikeDet (Ours)} & 21.8 & 68.4 & \textbf{41.2} \\
    \bottomrule
\end{tabular}
\caption{Performance of object detection on event-based Gen1. Rows marked (ANN) are Artificial Neural Network baselines; all others are SNNs.}
\label{tab:cross_dataset}
\end{table}

\subsection{DVS and Remote Sensing Detection}
As reported in Table~\ref{tab:cross_dataset}, SpikeDet achieves the state-of-the-art performance on the event-based Gen1 dataset in terms of mAP@50:95 among SNN-based models, without any specialized adaptation for DVS (Dynamic Vision Sensor) data, highlighting strong generalization capability across diverse modalities. SpikeDet also surpasses both ANN and SNN baselines on the NWPU and SSDD remote sensing datasets, as shown in Table~\ref{tab:remote_sense_dataset}, confirming its suitability for resource-constrained edge-based aerial imagery applications.

\begin{figure*}[t]
    \centering
    \setlength{\tabcolsep}{1pt}
    \renewcommand{\arraystretch}{0.45}
    \begin{tabular}{cccccc}
        \includegraphics[width=0.16\textwidth]{heatmap/person_gt.jpg} &
        \includegraphics[width=0.16\textwidth]{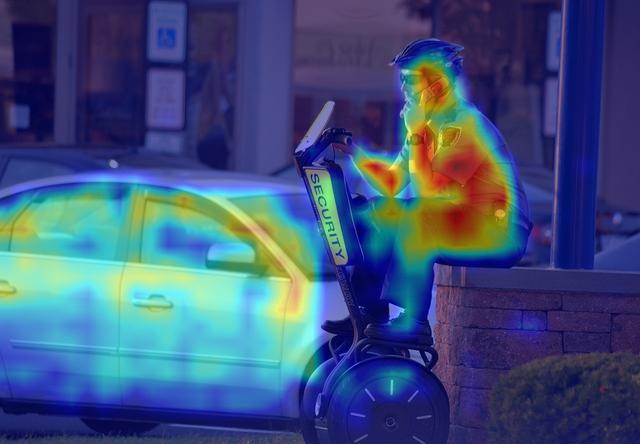} &
        \includegraphics[width=0.16\textwidth]{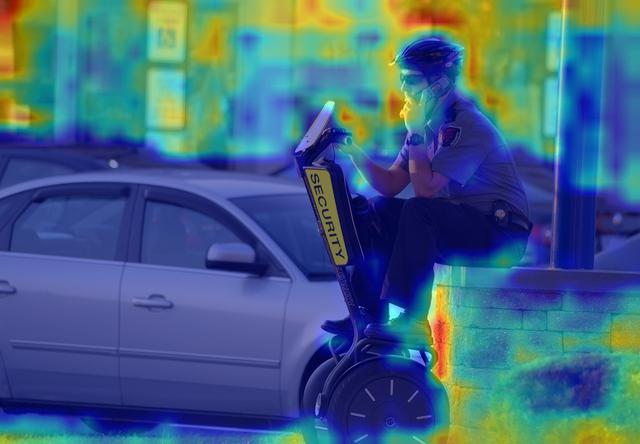} &
        \includegraphics[width=0.16\textwidth]{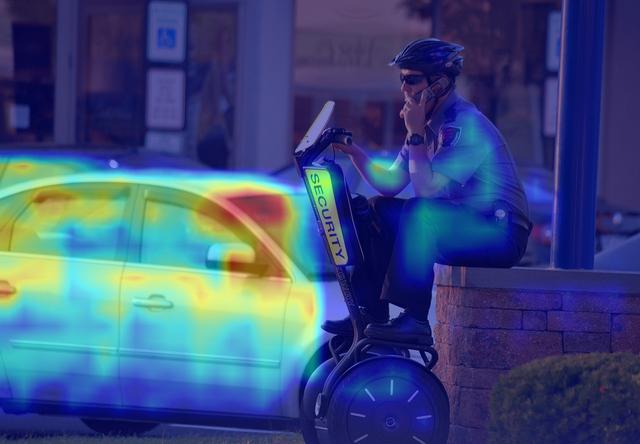} &
        \includegraphics[width=0.16\textwidth]{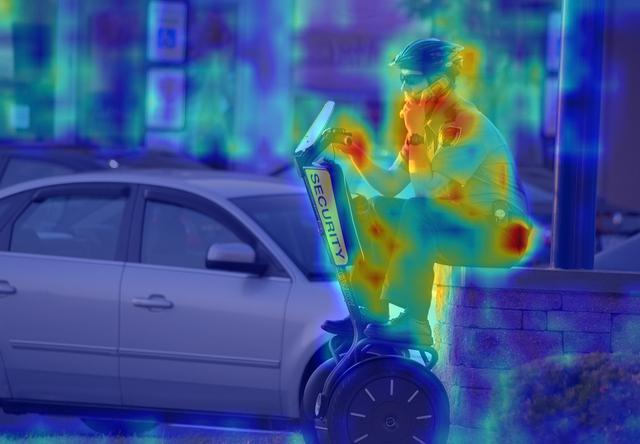} &
        \includegraphics[width=0.16\textwidth]{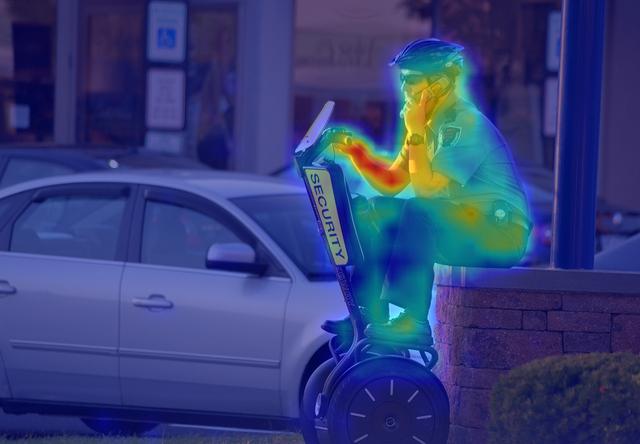} \\

        \includegraphics[width=0.16\textwidth]{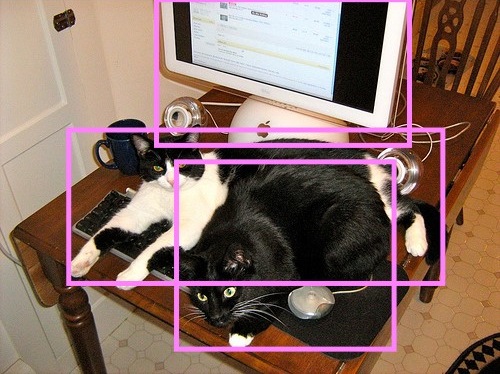} &
        \includegraphics[width=0.16\textwidth]{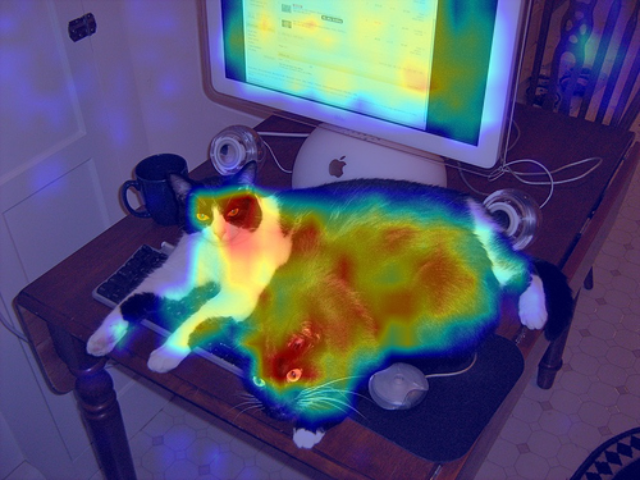} &
        \includegraphics[width=0.16\textwidth]{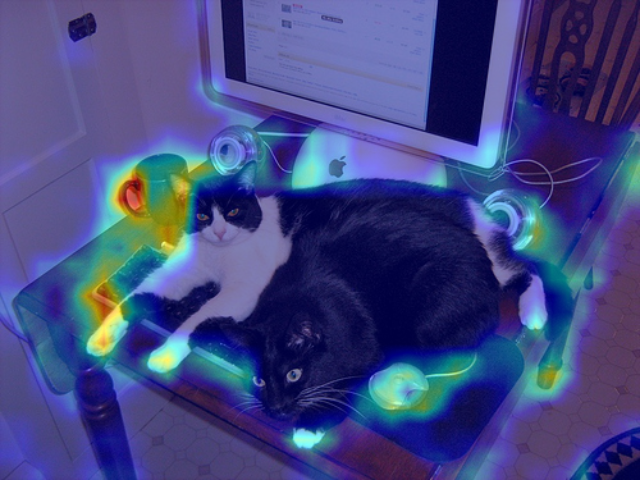} &
        \includegraphics[width=0.16\textwidth]{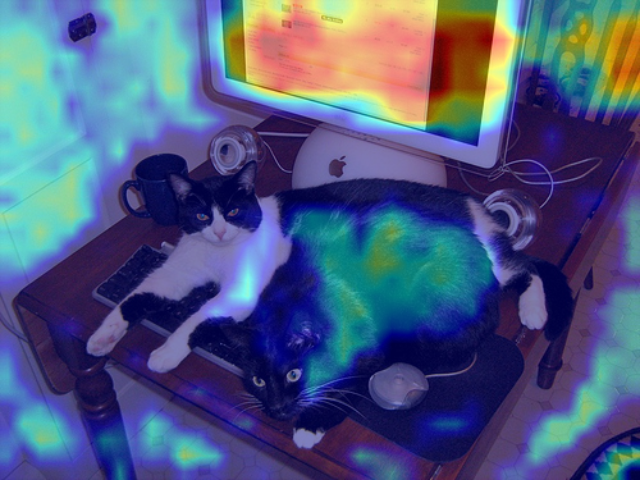} &
        \includegraphics[width=0.16\textwidth]{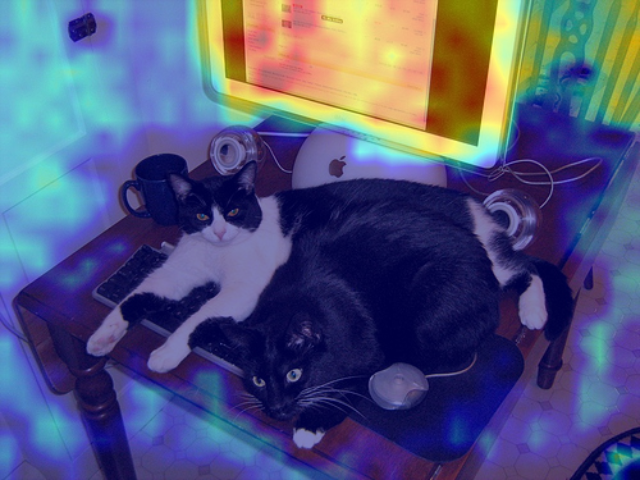} &
        \includegraphics[width=0.16\textwidth]{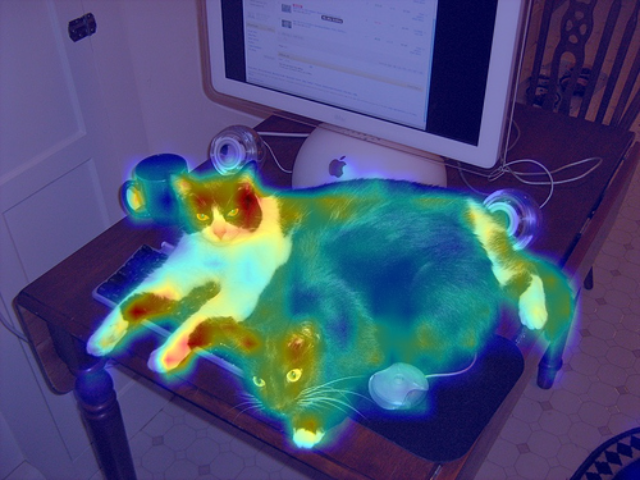} \\

        \includegraphics[width=0.16\textwidth]{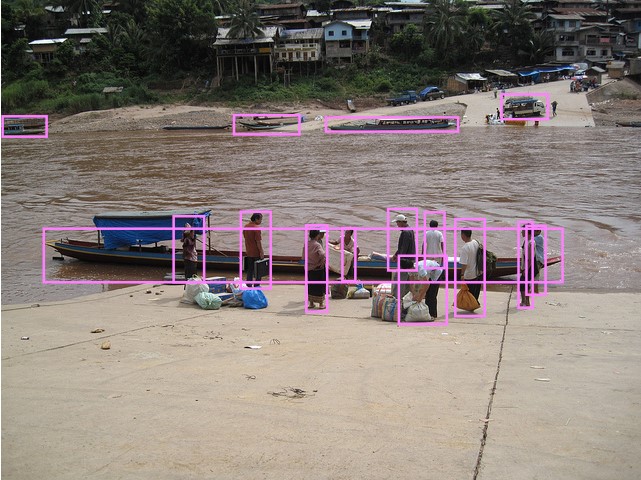} &
        \includegraphics[width=0.16\textwidth]{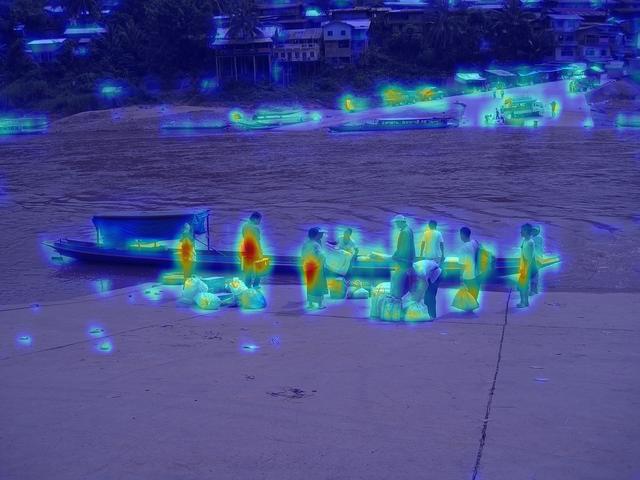} &
        \includegraphics[width=0.16\textwidth]{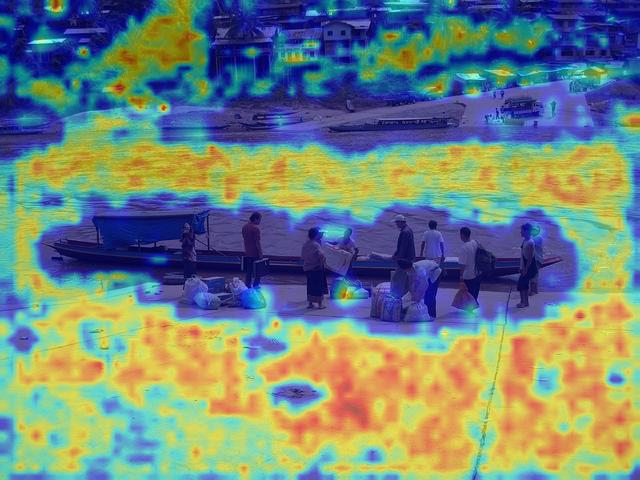} &
        \includegraphics[width=0.16\textwidth]{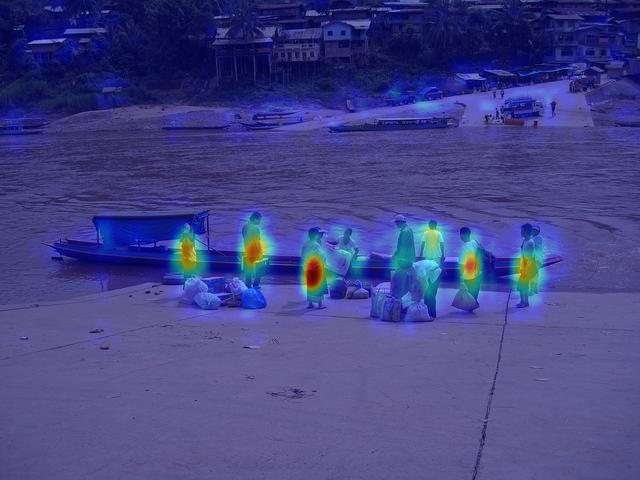} &
        \includegraphics[width=0.16\textwidth]{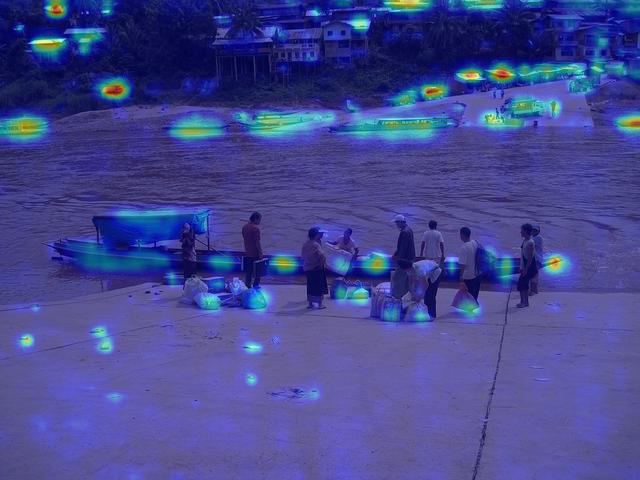} &
        \includegraphics[width=0.16\textwidth]{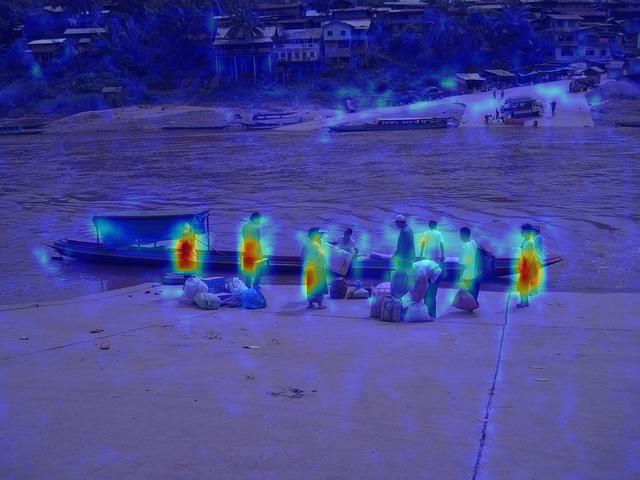} \\
        \\[3pt]
        (a) Groundtruth & (b) Ours & (c) Remove GM & (d) Remove LA & (e) QKCA & (f) SDSA3 \\
    \end{tabular}
    \caption{The pink boxes in the input images enclose the objects, while the heatmaps indicate the regions where the attention module focuses, derived from intermediate-layer features.}
    \label{fig:attn_compare}
\end{figure*}

\subsection{Ablation Study}
\label{sec:exp_ablation}
To assess the effectiveness of our design, we conduct detailed ablation studies on the representative COCO object detection dataset using our SpikeDet model.

\begin{table}[htbp]
\small

    \centering
\begin{tabular}{cccc}
\toprule
Model & $T$ & mAP@50 (\%) & mAP@50:95 (\%) \\
\midrule
SpikeDet-S & 4 & 59.9 & 44.2 \\
SpikeDet-M & 4 & 65.4 & 48.9 \\
SpikeDet-L & 3 & 66.1 & 49.5 \\
SpikeDet-L & 4 & 67.2 & 50.5 \\
SpikeDet-X & 4 & 67.6 & 51.0 \\
\bottomrule
\end{tabular}
\caption{Performance of SpikeDet under short time windows.}
\label{tab:ablation_timewindow}
\end{table}

\textbf{Analysis of $T$.} To assess SpikeDet's performance under short time windows, we evaluate SpikeDet models under various $T$ settings. As shown in Table~\ref{tab:ablation_timewindow}, \textbf{SpikeDet achieves strong performance even with $T=3$ or $4$}. This robustness reflects the high expressivity of TM-LIF neurons and the proposed attention mechanism, underscoring the practicality of our approach for real-world deployment. Appendix~\ref{appendix:timestep} reports results across all model scales and time windows.

\textbf{Analysis of Neuron.}
To validate the representational capacity advantage of TM-LIF over vanilla LIF, we replace TM-LIF in SpikeDet-S with vanilla LIF and train two baselines using STBP (Spatial Temporal BackPropagation) and multi-bit training with STE, respectively. All three models share the same backbone and time window $T=4$; the multi-bit STE LIF baseline also shares TM-LIF's training recipe. As shown in Table~\ref{tab:ablation_neuron}, TM-LIF achieves higher accuracy than both LIF baselines, supporting the contribution of the proposed neuron beyond the backbone and training recipe.

\begin{table}[h]
\small

    \centering
\setlength{\tabcolsep}{3pt}
\begin{tabular*}{\linewidth}{@{\extracolsep{\fill}}ccccc@{}}
\toprule
Neuron & $T$ & Training & mAP$_{50}$ & mAP$_{50:95}$ \\
\midrule
TM-LIF (Ours) & 4 & Multi-bit STE & 59.9 & 44.2 \\
Vanilla LIF & 4 & STBP & 46.5 & 31.6 \\
Vanilla LIF & 4 & Multi-bit STE & 53.1 & 37.9 \\
\bottomrule
\end{tabular*}
\caption{Performance of SpikeDet with different neurons.}
\label{tab:ablation_neuron}
\end{table}

\textbf{Analysis of Attention.}
We evaluate DSSA along two axes: whether each of its design choices (the dual-stream decomposition and the QV-only formulation) is necessary, and how it compares against existing spiking attention mechanisms. Controlled structural modifications (Table~\ref{tab:ablation_attention}) show that removing either GlobalMixer (GM) or LocalAmplifier (LA) degrades accuracy, confirming that both cues contribute, while restoring QK interactions via a Key branch yields no gain, indicating that explicit pairwise token interactions are unnecessary under spike-driven activations. Against representative SNN attention baselines (SDSA-1~\cite{yao2023sdtv1}, SDSA-3~\cite{yao2025scaling}, QKTA, and QKCA~\cite{zhou2024qkformer}) trained under identical settings, DSSA attains the highest accuracy at linear complexity (Table~\ref{tab:ablation_attention_2}), and its inference consumes only \textbf{36\%} of SDSA-3's energy. We also test SSSA~\cite{wang2025spiking}, but its axis-wise summation followed by matrix multiplication produces excessively large values, inducing gradient vanishing during training. EigenCAM visualizations in Figure~\ref{fig:attn_compare} further show that DSSA localizes objects with more complete and coherent semantic regions than the baselines.

\begin{table}[h]
\small

    \centering
\begin{tabular}{ccc}
\toprule
Attention & mAP@50(\%) & mAP@50:95(\%) \\
\midrule
DSSA(Ours) & 61.0 & 44.9 \\
Remove GlobalMixer & 60.5 & 44.4 \\
Remove LocalAmplifier & 60.5 & 44.4 \\
Add $K$ Branch & 60.8 & 44.7 \\
\bottomrule
\end{tabular}
\caption{Architecture ablation of DSSA.}
\label{tab:ablation_attention}
\end{table}

\begin{table}[h]
\small
\setlength{\tabcolsep}{3pt}

    \centering
\begin{tabular}{ccc}
\toprule
Attention & mAP@50(\%) & mAP@50:95(\%) \\
\midrule
DSSA (Ours) & 61.0 & 44.9 \\
SDSA-1 \cite{yao2023sdtv1} & 57.0 & 41.5 \\
SDSA-3 \cite{yao2025scaling} & 60.2 & 44.2 \\
QKTA \cite{zhou2024qkformer} & 59.8 & 44.1 \\
QKCA \cite{zhou2024qkformer} & 60.0 & 43.9 \\
\bottomrule
\end{tabular}
\caption{Comparison of various attention mechanisms.}
\label{tab:ablation_attention_2}
\end{table}

\subsection{Applications Beyond Object Detection}
To assess the generalizability of TM-LIF and DSSA beyond detection, we integrate them into E-SpikeFormer~\cite{yao2025scaling}, a spiking Transformer backbone, and evaluate on two additional benchmarks. On ImageNet-1K, our approach attains a competitive Top-1 accuracy of \textbf{79.7\%}, surpassing numerous existing models of comparable or larger scale (Table~\ref{tab:imagenet}, Appendix~\ref{appendix:more_task}).

For dense prediction, we further fine-tune the ImageNet-pretrained backbone with a segmentation head on ADE20K; the resulting \textbf{9.3M}-parameter model attains an mIoU of \textbf{42.6\%}, outperforming both larger ANN and SNN baselines. Together with the YOLOv12-based detection experiments above, these results confirm that our components generalize across both CNN and Transformer backbones and across various computer vision tasks.

\section{Conclusion}
We present \textit{SpikeDet}, a fully spiking object detector built around two co-designed components: the \textit{TM-LIF} neuron, which raises representational precision through time-modulated dynamics, and the \textit{Dual-Stream Spiking Attention} module, which realises linear-complexity global-local spatial modeling via a QV-only design. Together these designs narrow the accuracy gap between SNNs and ANNs  while preserving spike-driven energy efficiency. These findings highlight SpikeDet as a promising foundation for deploying SNNs in complex and challenging real-world applications.

\section*{Acknowledgments}
This work was supported by the National Natural Science Foundation of China (No.~T2421002). It was also supported by Shanghai Artificial Intelligence Laboratory.

{\normalsize
\bibliography{aaai2027}

\begin{thebibliography}{49}
\providecommand{\natexlab}[1]{#1}

\bibitem[{Carion et~al.(2020)Carion, Massa, Synnaeve, Usunier, Kirillov, and
  Zagoruyko}]{carion2020end}
Carion, N.; Massa, F.; Synnaeve, G.; Usunier, N.; Kirillov, A.; and Zagoruyko,
  S. 2020.
\newblock End-to-end object detection with transformers.
\newblock In \emph{European conference on computer vision}, 213--229. Springer.

\bibitem[{Chen et~al.(2023)Chen, Zeng, Zhang, and Zhou}]{chen2023cs}
Chen, C.; Zeng, W.; Zhang, X.; and Zhou, Y. 2023.
\newblock CS n Net: a remote sensing detection network breaking the
  second-order limitation of transformers with recursive convolutions.
\newblock \emph{IEEE Transactions on Geoscience and Remote Sensing}.

\bibitem[{Chen(2018)}]{chen2018pseudo}
Chen, N.~F. 2018.
\newblock Pseudo-labels for supervised learning on dynamic vision sensor data,
  applied to object detection under ego-motion.
\newblock In \emph{Proceedings of the IEEE conference on computer vision and
  pattern recognition workshops}, 644--653.

\bibitem[{Cheng, Han, and Lu(2017)}]{cheng2017remote}
Cheng, G.; Han, J.; and Lu, X. 2017.
\newblock Remote sensing image scene classification: Benchmark and state of the
  art.
\newblock \emph{Proceedings of the IEEE}, 105(10): 1865--1883.

\bibitem[{Davies et~al.(2018)Davies, Srinivasa, Lin, Chinya, Cao, Choday,
  Dimou, Joshi, Imam, Jain et~al.}]{davies2018loihi}
Davies, M.; Srinivasa, N.; Lin, T.-H.; Chinya, G.; Cao, Y.; Choday, S.~H.;
  Dimou, G.; Joshi, P.; Imam, N.; Jain, S.; et~al. 2018.
\newblock Loihi: A neuromorphic manycore processor with on-chip learning.
\newblock \emph{IEEE Micro}, 38(1): 82--99.

\bibitem[{De~Tournemire et~al.(2020)De~Tournemire, Nitti, Perot, Migliore, and
  Sironi}]{de2020large}
De~Tournemire, P.; Nitti, D.; Perot, E.; Migliore, D.; and Sironi, A. 2020.
\newblock A large scale event-based detection dataset for automotive.
\newblock \emph{arXiv preprint arXiv:2001.08499}.

\bibitem[{Deng and Gu(2021)}]{deng2021optimal}
Deng, S.; and Gu, S. 2021.
\newblock Optimal conversion of conventional artificial neural networks to
  spiking neural networks.
\newblock \emph{arXiv preprint arXiv:2103.00476}.

\bibitem[{Deperrois and Graupner(2020)}]{deperrois2020short}
Deperrois, N.; and Graupner, M. 2020.
\newblock Short-term depression and long-term plasticity together tune
  sensitive range of synaptic plasticity.
\newblock \emph{PLoS computational biology}, 16(9): e1008265.

\bibitem[{Deubel and Schneider(1996)}]{deubel1996saccade}
Deubel, H.; and Schneider, W.~X. 1996.
\newblock Saccade target selection and object recognition: Evidence for a
  common attentional mechanism.
\newblock \emph{Vision research}, 36(12): 1827--1837.

\bibitem[{Ding et~al.(2025)Ding, Zuo, Jing, He, and Deng}]{ding2025rethinking}
Ding, Y.; Zuo, L.; Jing, M.; He, P.; and Deng, H. 2025.
\newblock Rethinking spiking neural networks from an ensemble learning
  perspective.
\newblock \emph{arXiv preprint arXiv:2502.14218}.

\bibitem[{Dosovitskiy et~al.(2020)Dosovitskiy, Beyer, Kolesnikov, Weissenborn,
  Zhai, Unterthiner, Dehghani, Minderer, Heigold, Gelly
  et~al.}]{dosovitskiy2020image}
Dosovitskiy, A.; Beyer, L.; Kolesnikov, A.; Weissenborn, D.; Zhai, X.;
  Unterthiner, T.; Dehghani, M.; Minderer, M.; Heigold, G.; Gelly, S.; et~al.
  2020.
\newblock An image is worth 16x16 words: Transformers for image recognition at
  scale.
\newblock \emph{arXiv preprint arXiv:2010.11929}.

\bibitem[{Girshick et~al.(2014)Girshick, Donahue, Darrell, and
  Malik}]{girshick2014rich}
Girshick, R.; Donahue, J.; Darrell, T.; and Malik, J. 2014.
\newblock Rich feature hierarchies for accurate object detection and semantic
  segmentation.
\newblock In \emph{Proceedings of the IEEE conference on computer vision and
  pattern recognition}, 580--587.

\bibitem[{Harris et~al.(2002)Harris, Henze, Hirase, Leinekugel, Dragoi,
  Czurk{\'o}, and Buzs{\'a}ki}]{harris2002spike}
Harris, K.~D.; Henze, D.~A.; Hirase, H.; Leinekugel, X.; Dragoi, G.;
  Czurk{\'o}, A.; and Buzs{\'a}ki, G. 2002.
\newblock Spike train dynamics predicts theta-related phase precession in
  hippocampal pyramidal cells.
\newblock \emph{Nature}, 417(6890): 738--741.

\bibitem[{Horowitz(2014)}]{horowitz20141}
Horowitz, M. 2014.
\newblock 1.1 computing's energy problem (and what we can do about it).
\newblock In \emph{2014 IEEE international solid-state circuits conference
  digest of technical papers (ISSCC)}, 10--14. IEEE.

\bibitem[{Jocher et~al.(2020)Jocher, Stoken, Borovec, Changyu, Hogan, Diaconu,
  Poznanski, Yu, Rai, Ferriday et~al.}]{jocher2020ultralytics}
Jocher, G.; Stoken, A.; Borovec, J.; Changyu, L.; Hogan, A.; Diaconu, L.;
  Poznanski, J.; Yu, L.; Rai, P.; Ferriday, R.; et~al. 2020.
\newblock ultralytics/yolov5: v3. 0.
\newblock \emph{Zenodo}.

\bibitem[{Kim et~al.(2018)Kim, Kim, Huh, Lee, and Choi}]{kim2018weightedSpikes}
Kim, J.; Kim, H.; Huh, S.; Lee, J.; and Choi, K. 2018.
\newblock Deep neural networks with weighted spikes.
\newblock \emph{Neurocomputing}, 311: 373--386.

\bibitem[{Kim et~al.(2020{\natexlab{a}})Kim, Park, Na, Kim, and
  Yoon}]{kim2020towards}
Kim, S.; Park, S.; Na, B.; Kim, J.; and Yoon, S. 2020{\natexlab{a}}.
\newblock Towards fast and accurate object detection in bio-inspired spiking
  neural networks through Bayesian optimization.
\newblock \emph{IEEE Access}, 9: 2633--2643.

\bibitem[{Kim et~al.(2020{\natexlab{b}})Kim, Park, Na, and
  Yoon}]{kim2020spiking}
Kim, S.; Park, S.; Na, B.; and Yoon, S. 2020{\natexlab{b}}.
\newblock Spiking-yolo: spiking neural network for energy-efficient object
  detection.
\newblock In \emph{Proceedings of the AAAI conference on artificial
  intelligence}, volume~34, 11270--11277.

\bibitem[{Li et~al.(2023)Li, Li, Geng, Jiang, Cheng, Zhang, Ke, Xu, and
  Chu}]{li2023yolov6}
Li, C.; Li, L.; Geng, Y.; Jiang, H.; Cheng, M.; Zhang, B.; Ke, Z.; Xu, X.; and
  Chu, X. 2023.
\newblock Yolov6 v3. 0: A full-scale reloading.
\newblock \emph{arXiv preprint arXiv:2301.05586}.

\bibitem[{Li et~al.(2022)Li, He, Dong, Kong, and Zeng}]{li2022spike}
Li, Y.; He, X.; Dong, Y.; Kong, Q.; and Zeng, Y. 2022.
\newblock Spike calibration: Fast and accurate conversion of spiking neural
  network for object detection and segmentation.
\newblock \emph{arXiv preprint arXiv:2207.02702}.

\bibitem[{Li et~al.(2025)Li, Gao, An, Chen, Zhang, Wen, Liu, and
  Zhang}]{li2025brain}
Li, Z.; Gao, T.; An, Y.; Chen, T.; Zhang, J.; Wen, Y.; Liu, M.; and Zhang, Q.
  2025.
\newblock Brain-Inspired Spiking Neural Networks for Energy-Efficient Object
  Detection.
\newblock In \emph{Proceedings of the Computer Vision and Pattern Recognition
  Conference}, 3552--3562.

\bibitem[{Liu et~al.(2021)Liu, Lin, Cao, Hu, Wei, Zhang, Lin, and
  Guo}]{liu2021swin}
Liu, Z.; Lin, Y.; Cao, Y.; Hu, H.; Wei, Y.; Zhang, Z.; Lin, S.; and Guo, B.
  2021.
\newblock Swin transformer: Hierarchical vision transformer using shifted
  windows.
\newblock In \emph{Proceedings of the IEEE/CVF international conference on
  computer vision}, 10012--10022.

\bibitem[{Luo et~al.(2024)Luo, Yao, Chou, Xu, and Li}]{luo2024integer}
Luo, X.; Yao, M.; Chou, Y.; Xu, B.; and Li, G. 2024.
\newblock Integer-valued training and spike-driven inference spiking neural
  network for high-performance and energy-efficient object detection.
\newblock In \emph{European Conference on Computer Vision}, 253--272. Springer.

\bibitem[{Miao et~al.(2025)Miao, Shen, Xu, Hamalainen, Xu, and
  Cong}]{miao2025spikingyolox}
Miao, W.; Shen, J.; Xu, Q.; Hamalainen, T.; Xu, Y.; and Cong, F. 2025.
\newblock SpikingYOLOX: Improved YOLOX Object Detection with Fast Fourier
  Convolution and Spiking Neural Networks.
\newblock In \emph{Proceedings of the AAAI Conference on Artificial
  Intelligence}, volume~39, 1465--1473.

\bibitem[{Pascanu, Montufar, and Bengio(2013)}]{pascanu2013number}
Pascanu, R.; Montufar, G.; and Bengio, Y. 2013.
\newblock On the number of response regions of deep feed forward networks with
  piece-wise linear activations.
\newblock \emph{arXiv preprint arXiv:1312.6098}.

\bibitem[{Perot et~al.(2020)Perot, De~Tournemire, Nitti, Masci, and
  Sironi}]{perot2020learning}
Perot, E.; De~Tournemire, P.; Nitti, D.; Masci, J.; and Sironi, A. 2020.
\newblock Learning to detect objects with a 1 megapixel event camera.
\newblock \emph{Advances in Neural Information Processing Systems}, 33:
  16639--16652.

\bibitem[{Qiu et~al.(2025)Qiu, Zhang, Zhang, Wei, Cao, Guo, Zhu, Shan, Yang,
  and Li}]{qiu2025quantized}
Qiu, X.; Zhang, M.; Zhang, J.; Wei, W.; Cao, H.; Guo, J.; Zhu, R.-J.; Shan, Y.;
  Yang, Y.; and Li, H. 2025.
\newblock Quantized Spike-driven Transformer.
\newblock \emph{arXiv preprint arXiv:2501.13492}.

\bibitem[{Redmon et~al.(2016)Redmon, Divvala, Girshick, and
  Farhadi}]{redmon2016you}
Redmon, J.; Divvala, S.; Girshick, R.; and Farhadi, A. 2016.
\newblock You only look once: Unified, real-time object detection.
\newblock In \emph{Proceedings of the IEEE conference on computer vision and
  pattern recognition}, 779--788.

\bibitem[{Redmon and Farhadi(2018)}]{redmon2018yolov3}
Redmon, J.; and Farhadi, A. 2018.
\newblock Yolov3: An incremental improvement.
\newblock \emph{arXiv preprint arXiv:1804.02767}.

\bibitem[{Shen et~al.(2025)Shen, Li, Li, Zhao, and Zeng}]{shen2025spikepack}
Shen, G.; Li, J.; Li, T.; Zhao, D.; and Zeng, Y. 2025.
\newblock $ SpikePack $: Enhanced Information Flow in Spiking Neural Networks
  with High Hardware Compatibility.
\newblock \emph{arXiv preprint arXiv:2501.14484}.

\bibitem[{Su et~al.(2023)Su, Chou, Hu, Li, Mei, Zhang, and Li}]{su2023deep}
Su, Q.; Chou, Y.; Hu, Y.; Li, J.; Mei, S.; Zhang, Z.; and Li, G. 2023.
\newblock Deep directly-trained spiking neural networks for object detection.
\newblock In \emph{Proceedings of the IEEE/CVF International Conference on
  Computer Vision}, 6555--6565.

\bibitem[{Tian, Ye, and Doermann(2025)}]{tian2025yolov12}
Tian, Y.; Ye, Q.; and Doermann, D. 2025.
\newblock Yolov12: Attention-centric real-time object detectors.
\newblock \emph{arXiv preprint arXiv:2502.12524}.

\bibitem[{Wang et~al.(2023)Wang, He, Nie, Guo, Liu, Wang, and
  Han}]{wang2024gold}
Wang, C.; He, W.; Nie, Y.; Guo, J.; Liu, C.; Wang, Y.; and Han, K. 2023.
\newblock Gold-YOLO: Efficient object detector via gather-and-distribute
  mechanism.
\newblock \emph{Advances in Neural Information Processing Systems}, 36.

\bibitem[{Wang et~al.(2025)Wang, Zhang, Zhang, Belatreche, Xiao, Liang, Shan,
  Sun, Zhang, and Yang}]{wang2025spiking}
Wang, S.; Zhang, M.; Zhang, D.; Belatreche, A.; Xiao, Y.; Liang, Y.; Shan, Y.;
  Sun, Q.; Zhang, E.; and Yang, Y. 2025.
\newblock Spiking vision transformer with saccadic attention.
\newblock \emph{arXiv preprint arXiv:2502.12677}.

\bibitem[{Wang et~al.(2019)Wang, Wang, Zhang, Dong, and Wei}]{wang2019sar}
Wang, Y.; Wang, C.; Zhang, H.; Dong, Y.; and Wei, S. 2019.
\newblock A SAR dataset of ship detection for deep learning under complex
  backgrounds.
\newblock \emph{remote sensing}, 11(7): 765.

\bibitem[{Wang et~al.(2024)Wang, Wang, Li, Qin, Jiang, Ma, and
  Tang}]{wang2024eas}
Wang, Z.; Wang, Z.; Li, H.; Qin, L.; Jiang, R.; Ma, D.; and Tang, H. 2024.
\newblock Eas-snn: End-to-end adaptive sampling and representation for
  event-based detection with recurrent spiking neural networks.
\newblock In \emph{European Conference on Computer Vision}, 310--328. Springer.

\bibitem[{Wu et~al.(2018)Wu, Deng, Li, Zhu, and Shi}]{wu2018spatio}
Wu, Y.; Deng, L.; Li, G.; Zhu, J.; and Shi, L. 2018.
\newblock Spatio-temporal backpropagation for training high-performance spiking
  neural networks.
\newblock \emph{Frontiers in neuroscience}, 12: 331.

\bibitem[{Xiao et~al.(2025)Xiao, Wang, Zhang, Wei, Shan, Liu, Jiang, and
  Zhang}]{xiao2025rethinking}
Xiao, Y.; Wang, S.; Zhang, D.; Wei, W.; Shan, Y.; Liu, X.; Jiang, Y.; and
  Zhang, M. 2025.
\newblock Rethinking Spiking Self-Attention Mechanism: Implementing a-XNOR
  Similarity Calculation in Spiking Transformers.
\newblock In \emph{Proceedings of the Computer Vision and Pattern Recognition
  Conference}, 5444--5454.

\bibitem[{Yao et~al.(2024)Yao, Hu, Hu, Xu, Zhou, Tian, XU, and
  Li}]{yao2024spikedriven}
Yao, M.; Hu, J.; Hu, T.; Xu, Y.; Zhou, Z.; Tian, Y.; XU, B.; and Li, G. 2024.
\newblock Spike-driven Transformer V2: Meta Spiking Neural Network Architecture
  Inspiring the Design of Next-generation Neuromorphic Chips.
\newblock In \emph{The Twelfth International Conference on Learning
  Representations}.

\bibitem[{Yao et~al.(2023{\natexlab{a}})Yao, Hu, Zhou, Yuan, Tian, Xu, and
  Li}]{yao2023sdtv1}
Yao, M.; Hu, J.; Zhou, Z.; Yuan, L.; Tian, Y.; Xu, B.; and Li, G.
  2023{\natexlab{a}}.
\newblock Spike-driven transformer.
\newblock \emph{Advances in neural information processing systems}, 36:
  64043--64058.

\bibitem[{Yao et~al.(2025)Yao, Qiu, Hu, Hu, Chou, Tian, Liao, Leng, Xu, and
  Li}]{yao2025scaling}
Yao, M.; Qiu, X.; Hu, T.; Hu, J.; Chou, Y.; Tian, K.; Liao, J.; Leng, L.; Xu,
  B.; and Li, G. 2025.
\newblock Scaling spike-driven transformer with efficient spike firing
  approximation training.
\newblock \emph{IEEE Transactions on Pattern Analysis and Machine
  Intelligence}.

\bibitem[{Yao et~al.(2023{\natexlab{b}})Yao, Zhao, Zhang, Hu, Deng, Tian, Xu,
  and Li}]{yao_attention_Pami}
Yao, M.; Zhao, G.; Zhang, H.; Hu, Y.; Deng, L.; Tian, Y.; Xu, B.; and Li, G.
  2023{\natexlab{b}}.
\newblock Attention Spiking Neural Networks.
\newblock \emph{IEEE Transactions on Pattern Analysis and Machine
  Intelligence}, 45(8): 9393--9410.

\bibitem[{Yin, Corradi, and Boht{\'e}(2021)}]{yin2021accurate}
Yin, B.; Corradi, F.; and Boht{\'e}, S.~M. 2021.
\newblock Accurate and efficient time-domain classification with adaptive
  spiking recurrent neural networks.
\newblock \emph{Nature Machine Intelligence}, 3(10): 905--913.

\bibitem[{Yu et~al.(2024)Yu, Chen, Wang, Zhan, Shao, Liu, and
  Xu}]{yu2024spikingvit}
Yu, L.; Chen, H.; Wang, Z.; Zhan, S.; Shao, J.; Liu, Q.; and Xu, S. 2024.
\newblock Spikingvit: a multi-scale spiking vision transformer model for
  event-based object detection.
\newblock \emph{IEEE Transactions on Cognitive and Developmental Systems}.

\bibitem[{Zhang et~al.(2024)Zhang, Li, Leng, Che, Liu, Guo, Liao, and
  Cheng}]{zhang2024automotive}
Zhang, H.; Li, Y.; Leng, L.; Che, K.; Liu, Q.; Guo, Q.; Liao, J.; and Cheng, R.
  2024.
\newblock Automotive object detection via learning sparse events by spiking
  neurons.
\newblock \emph{IEEE Transactions on Cognitive and Developmental Systems}.

\bibitem[{Zhang et~al.(2025)Zhang, Zhou, Wang, Wei, Liu, Sun, Zhang, Yang, and
  Li}]{zhang2025spatialtemporal}
Zhang, J.; Zhou, X.; Wang, S.; Wei, W.; Liu, H.; Sun, Q.; Zhang, M.; Yang, Y.;
  and Li, H. 2025.
\newblock Unveiling the Spatial-temporal Effective Receptive Fields of Spiking
  Neural Networks.
\newblock In \emph{Advances in Neural Information Processing Systems}.

\bibitem[{Zhang et~al.(2020)Zhang, Gu, Zheng, Ma, and Pan}]{zhang2020efficient}
Zhang, M.; Gu, Z.; Zheng, N.; Ma, D.; and Pan, G. 2020.
\newblock Efficient spiking neural networks with logarithmic temporal coding.
\newblock \emph{IEEE access}, 8: 98156--98167.

\bibitem[{Zhao et~al.(2024)Zhao, Lv, Xu, Wei, Wang, Dang, Liu, and
  Chen}]{zhao2024rtdetrs}
Zhao, Y.; Lv, W.; Xu, S.; Wei, J.; Wang, G.; Dang, Q.; Liu, Y.; and Chen, J.
  2024.
\newblock Detrs beat yolos on real-time object detection.
\newblock In \emph{Proceedings of the IEEE/CVF Conference on Computer Vision
  and Pattern Recognition}, 16965--16974.

\bibitem[{Zhou et~al.(2024)Zhou, Zhang, Zhou, Yu, Huang, Fan, Yuan, Ma, Zhou,
  and Tian}]{zhou2024qkformer}
Zhou, C.; Zhang, H.; Zhou, Z.; Yu, L.; Huang, L.; Fan, X.; Yuan, L.; Ma, Z.;
  Zhou, H.; and Tian, Y. 2024.
\newblock QKFormer: Hierarchical Spiking Transformer using QK Attention.
\newblock \emph{Advances in Neural Information Processing Systems}, 37:
  13074--13098.

\end{thebibliography}


\begin{thebibliography}{25}
\providecommand{\natexlab}[1]{#1}

\bibitem[{Bojkovi{\'c}, Wu, and Gu(2025)}]{bojkovic2025temporal}
Bojkovi{\'c}, V.; Wu, X.; and Gu, B. 2025.
\newblock Temporal Misalignment in ANN-SNN Conversion and Its Mitigation via
  Probabilistic Spiking Neurons.
\newblock \emph{arXiv preprint arXiv:2502.14487}.

\bibitem[{Bu et~al.(2021)Bu, Fang, Ding, DAI, Yu, and Huang}]{bu2021optimal}
Bu, T.; Fang, W.; Ding, J.; DAI, P.; Yu, Z.; and Huang, T. 2021.
\newblock Optimal ANN-SNN Conversion for High-accuracy and Ultra-low-latency
  Spiking Neural Networks.
\newblock In \emph{International Conference on Learning Representations}.

\bibitem[{Deng et~al.(2009)Deng, Dong, Socher, Li, Li, and
  Fei-Fei}]{deng2009imagenet}
Deng, J.; Dong, W.; Socher, R.; Li, L.-J.; Li, K.; and Fei-Fei, L. 2009.
\newblock Imagenet: A large-scale hierarchical image database.
\newblock In \emph{2009 IEEE Conference on Computer Vision and Pattern
  Recognition}, 248--255. IEEE.

\bibitem[{Deng et~al.(2022)Deng, Li, Zhang, and Gu}]{deng2022temporal}
Deng, S.; Li, Y.; Zhang, S.; and Gu, S. 2022.
\newblock Temporal Efficient Training of Spiking Neural Network via Gradient
  Re-weighting.
\newblock In \emph{International Conference on Learning Representations}.

\bibitem[{Fang et~al.(2021)Fang, Yu, Chen, Huang, Masquelier, and
  Tian}]{fang2021deep}
Fang, W.; Yu, Z.; Chen, Y.; Huang, T.; Masquelier, T.; and Tian, Y. 2021.
\newblock Deep residual learning in spiking neural networks.
\newblock \emph{Advances in Neural Information Processing Systems}, 34:
  21056--21069.

\bibitem[{Guo et~al.(2025)Guo, Zhang, Jie, Liu, Tong, Chen, Peng, and
  Ma}]{guo2025reverb}
Guo, Y.; Zhang, Y.; Jie, Z.; Liu, X.; Tong, X.; Chen, Y.; Peng, W.; and Ma, Z.
  2025.
\newblock ReverB-SNN: Reversing Bit of the Weight and Activation for Spiking
  Neural Networks.
\newblock \emph{arXiv preprint arXiv:2506.07720}.

\bibitem[{Hu et~al.(2024)Hu, Deng, Wu, Yao, and Li}]{hu2021advancing}
Hu, Y.; Deng, L.; Wu, Y.; Yao, M.; and Li, G. 2024.
\newblock Advancing Spiking Neural Networks Toward Deep Residual Learning.
\newblock \emph{IEEE Transactions on Neural Networks and Learning Systems},
  1--15.

\bibitem[{Hu et~al.(2023)Hu, Zheng, Jiang, and Pan}]{hu2023fast}
Hu, Y.; Zheng, Q.; Jiang, X.; and Pan, G. 2023.
\newblock Fast-snn: Fast spiking neural network by converting quantized ann.
\newblock \emph{IEEE Transactions on Pattern Analysis and Machine
  Intelligence}, 45(12): 14546--14562.

\bibitem[{Huang et~al.(2024)Huang, Shi, Hao, Bu, Ding, Yu, and
  Huang}]{huang2024towards}
Huang, Z.; Shi, X.; Hao, Z.; Bu, T.; Ding, J.; Yu, Z.; and Huang, T. 2024.
\newblock Towards High-performance Spiking Transformers from ANN to SNN
  Conversion.
\newblock In \emph{Proceedings of the 32nd ACM International Conference on
  Multimedia}, 10688--10697.

\bibitem[{Lee et~al.(2025)Lee, Li, Kim, Xiao, and Panda}]{lee2024spiking}
Lee, D.; Li, Y.; Kim, Y.; Xiao, S.; and Panda, P. 2025.
\newblock Spiking Transformer with Spatial-Temporal Attention.
\newblock In \emph{Proceedings of the IEEE/CVF Conference on Computer Vision
  and Pattern Recognition (CVPR)}, 13948--13958.

\bibitem[{Li et~al.(2021)Li, Liu, Wang, Wu, Liu, and Li}]{li2021boosting}
Li, S.; Liu, Z.; Wang, Z.; Wu, D.; Liu, Z.; and Li, S.~Z. 2021.
\newblock Boosting discriminative visual representation learning with
  scenario-agnostic mixup.
\newblock \emph{arXiv preprint arXiv:2111.15454}.

\bibitem[{Lin et~al.(2014)Lin, Maire, Belongie, Hays, Perona, Ramanan,
  Doll{\'a}r, and Zitnick}]{lin2014microsoft}
Lin, T.-Y.; Maire, M.; Belongie, S.; Hays, J.; Perona, P.; Ramanan, D.;
  Doll{\'a}r, P.; and Zitnick, C.~L. 2014.
\newblock Microsoft coco: Common objects in context.
\newblock In \emph{European Conference on Computer Vision}, 740--755. Springer.

\bibitem[{Nguyen et~al.(2025)Nguyen, Araya, Fono, and
  Kutyniok}]{nguyen2025time}
Nguyen, D.~A.; Araya, E.; Fono, A.; and Kutyniok, G. 2025.
\newblock Time to Spike? Understanding the Representational Power of Spiking
  Neural Networks in Discrete Time.
\newblock \emph{arXiv preprint arXiv:2505.18023}.

\bibitem[{Shi, Hao, and Yu(2024)}]{shi2024spikingresformer}
Shi, X.; Hao, Z.; and Yu, Z. 2024.
\newblock SpikingResformer: bridging ResNet and vision transformer in spiking
  neural networks.
\newblock In \emph{Proceedings of the IEEE/CVF Conference on Computer Vision
  and Pattern Recognition}, 5610--5619.

\bibitem[{Vasu et~al.(2023)Vasu, Gabriel, Zhu, Tuzel, and
  Ranjan}]{vasu2023fastvit}
Vasu, P. K.~A.; Gabriel, J.; Zhu, J.; Tuzel, O.; and Ranjan, A. 2023.
\newblock Fastvit: A fast hybrid vision transformer using structural
  reparameterization.
\newblock In \emph{Proceedings of the IEEE/CVF international conference on
  computer vision}, 5785--5795.

\bibitem[{Wang et~al.(2024)Wang, Liang, Zhang, Gu, and Geng}]{wang2024pssd}
Wang, H.; Liang, X.; Zhang, T.; Gu, Y.; and Geng, W. 2024.
\newblock PSSD-Transformer: Powerful Sparse Spike-Driven Transformer for Image
  Semantic Segmentation.
\newblock In \emph{Proceedings of the 32nd ACM International Conference on
  Multimedia}, 758--767.

\bibitem[{Wang et~al.(2021)Wang, Xie, Li, Fan, Song, Liang, Lu, Luo, and
  Shao}]{wang2021pyramid}
Wang, W.; Xie, E.; Li, X.; Fan, D.-P.; Song, K.; Liang, D.; Lu, T.; Luo, P.;
  and Shao, L. 2021.
\newblock Pyramid vision transformer: A versatile backbone for dense prediction
  without convolutions.
\newblock In \emph{Proceedings of the IEEE/CVF international conference on
  computer vision}, 568--578.

\bibitem[{Wang et~al.(2023{\natexlab{a}})Wang, Fang, Cao, Zhang, Wang, and
  Xu}]{wang2023masked}
Wang, Z.; Fang, Y.; Cao, J.; Zhang, Q.; Wang, Z.; and Xu, R.
  2023{\natexlab{a}}.
\newblock Masked spiking transformer.
\newblock In \emph{Proceedings of the IEEE/CVF International Conference on
  Computer Vision}, 1761--1771.

\bibitem[{Wang et~al.(2023{\natexlab{b}})Wang, Zhang, Lian, Cui, Yan, and
  Tang}]{10361844}
Wang, Z.; Zhang, Y.; Lian, S.; Cui, X.; Yan, R.; and Tang, H.
  2023{\natexlab{b}}.
\newblock Toward High-Accuracy and Low-Latency Spiking Neural Networks With
  Two-Stage Optimization.
\newblock \emph{IEEE Transactions on Neural Networks and Learning Systems},
  1--15.

\bibitem[{Wei et~al.(2025)Wei, Zhang, Zhou, Belatreche, Shan, Liang, Cao,
  Zhang, and Yang}]{wei2025qp}
Wei, W.; Zhang, M.; Zhou, Z.; Belatreche, A.; Shan, Y.; Liang, Y.; Cao, H.;
  Zhang, J.; and Yang, Y. 2025.
\newblock QP-SNN: Quantized and Pruned Spiking Neural Networks.
\newblock \emph{arXiv preprint arXiv:2502.05905}.

\bibitem[{Xu et~al.(2024)Xu, Wang, Chen, Zheng, Wei, and Liu}]{xu2024gtp}
Xu, X.; Wang, S.; Chen, Y.; Zheng, Y.; Wei, Z.; and Liu, J. 2024.
\newblock GTP-ViT: efficient Vision transformers via graph-based token
  propagation.
\newblock In \emph{Proceedings of the IEEE/CVF Winter Conference on
  Applications of Computer Vision}, 86--95.

\bibitem[{Yu et~al.(2022)Yu, Luo, Zhou, Si, Zhou, Wang, Feng, and
  Yan}]{yu2022metaformer}
Yu, W.; Luo, M.; Zhou, P.; Si, C.; Zhou, Y.; Wang, X.; Feng, J.; and Yan, S.
  2022.
\newblock Metaformer is actually what you need for vision.
\newblock In \emph{Proceedings of the IEEE/CVF conference on computer vision
  and pattern recognition}, 10819--10829.

\bibitem[{Zhou et~al.(2017)Zhou, Zhao, Puig, Fidler, Barriuso, and
  Torralba}]{zhou2017scene}
Zhou, B.; Zhao, H.; Puig, X.; Fidler, S.; Barriuso, A.; and Torralba, A. 2017.
\newblock Scene parsing through ade20k dataset.
\newblock In \emph{Proceedings of the IEEE Conference on Computer Vision and
  Pattern Recognition}, 633--641.

\bibitem[{Zhou et~al.(2024)Zhou, Che, Fang, Tian, Zhu, Yan, Tian, and
  Yuan}]{zhou2024spikformer}
Zhou, Z.; Che, K.; Fang, W.; Tian, K.; Zhu, Y.; Yan, S.; Tian, Y.; and Yuan, L.
  2024.
\newblock Spikformer v2: Join the high accuracy club on imagenet with an snn
  ticket.
\newblock \emph{arXiv preprint arXiv:2401.02020}.

\bibitem[{Zhou et~al.(2022)Zhou, Zhu, He, Wang, Yan, Tian, and
  Yuan}]{zhou2022spikformer}
Zhou, Z.; Zhu, Y.; He, C.; Wang, Y.; Yan, S.; Tian, Y.; and Yuan, L. 2022.
\newblock Spikformer: When spiking neural network meets transformer.
\newblock \emph{arXiv preprint arXiv:2209.15425}.

\end{thebibliography}
}

\appendix

\clearpage

\section{Input Space Partitioning\\Capacity Analysis}
\label{app:tm_expressivity}
\label{appendix:proof}

In this section, we first reduce region counting to a scalar recurrence (Section~\ref{app:tm_setup}) and establish LIF's quadratic upper bound (Section~\ref{app:tm_lif_bound}). Building on this, Sections~\ref{app:tm_lower} and~\ref{app:tm_upper} derive matching lower and upper bounds for TM-LIF, proving Theorem~\ref{thm:tm_capacity}. We extend the comparison to layers and discuss propagation through deeper networks in Section~\ref{app:tm_layer}.

\subsection{Setup and Scalar Reduction}
\label{app:tm_setup}

We first normalize both neuron models and reduce input-region counting to locating feasible threshold crossings in one scalar input.

Consider a static input $x\in\mathbb R^d$ and a neuron receiving
$I_t=\langle w,x\rangle+b$ at every timestep, with $w\ne0$ and
$V_{\mathrm{th}}>0$. An input region consists of the inputs inducing
one complete spike sequence $(S_1,\ldots,S_T)$; only regions with
nonempty interior are counted. All neuronal parameters and the initial
potential are fixed as $x$ varies.

For TM-LIF, let $\omega_t=2^{T-t}$, including $\omega_0=2^T$, and set
\[
z=\frac{\langle w,x\rangle+b}{V_{\mathrm{th}}},\qquad
v_t=\frac{V_t}{\omega_tV_{\mathrm{th}}},\qquad
h_t=\frac{H_t}{\omega_tV_{\mathrm{th}}}.
\]
The dynamics become
\begin{equation}
\begin{aligned}
v_t&=q h_{t-1}+z, & s_t&=\mathbf1_{\{v_t>1\}},\\
h_t&=v_t-s_t, & q&=2\beta\in[0,2].
\end{aligned}
\label{eq:tm_normalized}
\end{equation}
For standard LIF, division by $V_{\mathrm{th}}$ gives the same recurrence
with $q=\beta\in[0,1]$. For each fixed $T$, the physical and normalized
initial potentials are in bijection. In particular, $H_0=0$ is equivalent
to $h_0=0$ in both models.

Since $w\ne0$, the scalar $z$ ranges over $\mathbb R$. Thus, counting
regions in $\mathbb R^d$ is equivalent to counting intervals in $z$.
Write $P_t(q,h_0)$ for this count after $t$ steps, and define
\[
P_0(q,h_0)=1,\qquad
\Delta_t(q,h_0)=P_t(q,h_0)-P_{t-1}(q,h_0).
\]
When $q,h_0$ are fixed, we omit them. The quantities in
Theorem~\ref{thm:tm_capacity} are
\begin{equation}
\begin{aligned}
P_{\mathrm{LIF}}(T)
 &=\max_{\substack{0\le q\le1\\h_0\in\mathbb R}}P_T(q,h_0),\\
P_{\mathrm{TM}}(T)
 &=\max_{\substack{0\le q\le2\\h_0\in\mathbb R}}P_T(q,h_0).
\end{aligned}
\label{eq:tm_maxima}
\end{equation}
These maxima exist because each count takes integer values between
$1$ and $2^T$.

For a fixed prefix $a_1,\ldots,a_{t-1}\in\{0,1\}$, expansion of
\eqref{eq:tm_normalized} gives
\begin{equation}
v_t=q^t h_0+D_tz-\sum_{j=1}^{t-1}q^{t-j}a_j,
\qquad D_t=\sum_{j=0}^{t-1}q^j>0.
\label{eq:tm_branch}
\end{equation}
Every earlier spike decision imposes an affine half-line constraint on
$z$. Hence each prefix has an interval as its feasible set. Its candidate
cut at step $t$ is
\begin{equation}
z_{t,a}=\frac{1+\sum_{j=1}^{t-1}q^{t-j}a_j-q^t h_0}{D_t}.
\label{eq:tm_candidate}
\end{equation}
It creates a new region precisely when it lies strictly inside the
prefix interval. Consequently, $\Delta_t$ counts these genuine new cuts,
and each prefix contributes at most one.

\subsection{Quadratic Upper Bound for Standard LIF}
\label{app:tm_lif_bound}

In this part, we give a self-contained proof of the standard LIF bound
in~\citetapp{nguyen2025time}, valid for every initial potential.
Suppose $0\le q\le1$, and define
\[
N_t=\sum_{i=1}^t s_i,\qquad X_t=h_t+N_t,
\qquad N_0=0,\quad X_0=h_0.
\]
Then
\begin{equation}
\begin{aligned}
X_t&=qX_{t-1}+(1-q)N_{t-1}+z,\\
N_t&=N_{t-1}+\mathbf1_{\{X_t>N_{t-1}+1\}}.
\end{aligned}
\label{eq:tm_monotone_counts}
\end{equation}
Both $X_t(z)$ and $N_t(z)$ are nondecreasing in $z$. To see this,
compare $z_1<z_2$ and induct on $t$. The initial values agree.
If both quantities are ordered at step $t-1$, the first line of
\eqref{eq:tm_monotone_counts} preserves the order of $X_t$, since
$q$ and $1-q$ are nonnegative. If the previous counts agree, the
second line preserves their order by comparing the same threshold.
If they differ, their integer-valued difference is at least one,
and the smaller count can increase by at most one. Thus their order
is again preserved.

As $N_t$ takes values in $\{0,\ldots,t\}$, it has at most $t$ jump
locations. At a genuine new cut, the preceding history is unchanged
locally and $s_t$ switches from zero to one, so $N_t$ jumps there.
It follows that $\Delta_t\le t$, and therefore
\begin{equation}
P_T(q,h_0)\le1+\sum_{t=1}^Tt
=1+\frac{T(T+1)}2.
\label{eq:tm_lif_upper}
\end{equation}
Taking the maximum proves the LIF part of
Theorem~\ref{thm:tm_capacity}.

\subsection{Constructive Lower Bound for TM-LIF}
\label{app:tm_lower}

We now construct distinct realizable partition boundaries from primitive binary words, establishing an exponential lower bound with zero initialization.

Set $q=2$ and $h_0=0$, corresponding to $\beta=1$ and $H_0=0$.
A binary word is \emph{primitive} if it is not a repetition of a shorter
word. For each cyclic equivalence class of primitive words of length
$t\ge2$, choose its lexicographically smallest representative
$a_1\cdots a_t$. It contains both symbols and starts with zero.
It also ends with one: otherwise rotating its trailing zeros to the
front would produce a smaller word.

Associate this representative with the periodic binary fraction
\[
z=0.\overline{a_1\cdots a_t}_2
=\frac{\sum_{i=1}^t2^{t-i}a_i}{2^t-1}.
\]
Let $r_i$ be the fractional part after shifting this periodic expansion
left by $i$ positions. Primitivity makes its $t$ rotations distinct, and
lexicographic minimality implies
\begin{equation}
\begin{gathered}
r_0=r_t=z,\qquad r_i>z\quad(1\le i<t),\\
2r_{i-1}=a_i+r_i.
\end{gathered}
\label{eq:tm_rotations}
\end{equation}
Induction using \eqref{eq:tm_normalized} yields, for $1\le i<t$,
\[
v_i=a_i+r_i-z,\qquad s_i=a_i,\qquad h_i=r_i-z.
\]
Indeed, $0<r_i-z<1$, so every threshold decision before step $t$
is strict. At step $t$, $a_t=1$ and $r_t=z$ give $v_t=1$.
The preceding strict decisions persist in a neighborhood of this
input. Within that neighborhood, $v_t$ has positive slope
$D_t=2^t-1$ in $z$, and hence this point genuinely splits the prefix
interval. Distinct representatives give distinct fractions and thus
distinct new cuts.

Every nonprimitive word has a period of length at most
$\lfloor t/2\rfloor$, so their number is at most
$\sum_{d=1}^{\lfloor t/2\rfloor}2^d$. Each primitive cyclic class
contains exactly $t$ words. Consequently, for $t\ge4$,
\begin{equation}
\Delta_t(2,0)
\ge\frac{2^t-\sum_{d=1}^{\lfloor t/2\rfloor}2^d}{t}
\ge\frac{2^{t-1}}{t}.
\label{eq:tm_constructive_lower}
\end{equation}
Since $P_T\ge\Delta_T$ and $P_T(2,0)\ge2$ also covers $T\le3$,
\begin{equation}
P_T(2,0)\ge\frac{2^{T-1}}{T}\qquad(T\ge1).
\label{eq:tm_zero_lower}
\end{equation}
This construction uses the same decay factor and zero initial
potential for every time window.

\subsection{Uniform Upper Bound for TM-LIF}
\label{app:tm_upper}

We next prove an upper bound that holds for all allowed decay factors and initial potentials, showing that the construction above achieves the optimal growth rate.

It remains to prove $P_T(q,h_0)=O(2^T/T)$ uniformly over
$q\in[0,2]$ and $h_0\in\mathbb R$. The range $q\le1$ follows from
\eqref{eq:tm_lif_upper}, since a quadratic polynomial is bounded by
an absolute constant times $2^T/T$ for $T\ge1$. We therefore fix
$1<q\le2$ and an arbitrary $h_0$.

\paragraph{Constraints at a new cut.}
For a genuine new cut at step $t$, let $a_1\cdots a_t$ be the word
immediately to its right. Then $a_t=1$. Approach the cut from this
side while keeping the branch fixed. Its limiting states satisfy
\begin{equation}
h_t=0,\qquad
a_i=1\Rightarrow h_i\ge0,\qquad
a_i=0\Rightarrow h_i\le1.
\label{eq:tm_cut_constraints}
\end{equation}
Here $h_t=0$ is the right-hand limit of the reset state; the actual
threshold convention remains $s_t=0$ when $v_t=1$.

Suppose the word contains $10^k$, where $0^k$ denotes $k$ consecutive
zeros. Starting from the reset after this one, the following $k$ zeros
give
\[
1\ge h_{i+k}=q^k h_i+D_kz\ge D_kz.
\]
The transformed variables
\[
h'_i=1-h_i,\qquad a'_i=1-a_i,\qquad z'=2-q-z
\]
satisfy the same algebraic recurrence and the two weak inequalities
in \eqref{eq:tm_cut_constraints}. Thus an occurrence of $01^k$
similarly implies $D_k(2-q-z)\le1$. If both patterns occur, then
\begin{equation}
|z|\le D_k^{-1},\qquad 0\le2-q\le2D_k^{-1}.
\label{eq:tm_run_constraints}
\end{equation}
For $k\ge4$, the inequality $D_k\ge k$ gives
$q\ge2-2/k\ge3/2$, and
\begin{equation}
D_k\ge q^{k-1}
\ge2^{k-1}(1-1/k)^{k-1}
\ge2^{k-1}/e.
\label{eq:tm_geometric_lower}
\end{equation}

Iterating the recurrence backward from the limiting state $h_t=0$
gives
\[
h_0=\sum_{i=1}^t q^{-i}a_i-z\sum_{i=1}^t q^{-i}.
\]
Let $b(a)=\sum_{i=1}^t2^{-i}a_i$ be the ordinary binary coordinate
of the word. Since $q\le2$, all $q^{-i}-2^{-i}$ are nonnegative, so
\begin{equation}
\begin{aligned}
|h_0-b(a)|
&\le\sum_{i=1}^{\infty}(q^{-i}-2^{-i})
      +|z|\sum_{i=1}^{\infty}q^{-i}\\
&=\frac{2-q+|z|}{q-1}
\le12e\,2^{-k}.
\end{aligned}
\label{eq:tm_prefix_localization}
\end{equation}
The final inequality follows from \eqref{eq:tm_run_constraints},
\eqref{eq:tm_geometric_lower}, and $q-1\ge1/2$.
Each length-$k$ binary prefix occupies a half-open interval of length
$2^{-k}$ in binary coordinates. For the fixed $h_0$, the interval in
\eqref{eq:tm_prefix_localization} therefore meets at most
\[
C_{\mathrm{p}}=\lceil24e\rceil+2
\]
such prefix intervals. This bound is independent of $q,h_0,t$, and $k$.

\paragraph{Counting words that avoid a pattern.}
We use the following elementary estimate.

\begin{lemma}
\label{lem:tm_avoidance}
For integers $k,L\ge0$, the number of length-$L$ binary words avoiding
$10^{k+1}$ is at most
\begin{equation}
2^{L+1}\exp(-c_0L2^{-k}),\qquad c_0=\frac{\log2}{16}.
\label{eq:tm_avoidance}
\end{equation}
The same bound holds for words avoiding $01^{k+1}$.
\end{lemma}

\begin{proof}
In a block of $B=2^{k+4}$ independent uniform binary digits, let
$X$ count occurrences of $10^{k+1}$. Then
\[
\mu=\mathbb E X=\frac{B-k-1}{2^{k+2}}\ge2.
\]
No nonempty proper prefix of this pattern is also a suffix.
Consequently, overlapping occurrences are mutually exclusive,
whereas occurrences on disjoint positions are independent.
Writing $X$ as a sum of occurrence indicators gives
$\operatorname{Var}(X)\le\mu$. Chebyshev's inequality yields
\[
\Pr(X=0)\le\frac{\operatorname{Var}(X)}{\mu^2}
\le\frac1\mu\le\frac12.
\]
A word avoiding the pattern must avoid it inside each of its
$\lfloor L/B\rfloor$ disjoint complete blocks. By independence,
the probability of avoidance is at most
\[
2^{-\lfloor L/B\rfloor}
\le2\exp\!\left(-\frac{\log2}{16}L2^{-k}\right).
\]
Multiplication by $2^L$ proves \eqref{eq:tm_avoidance}.
Complementing all digits proves the second assertion.
\end{proof}

\paragraph{Summing over new cuts.}
For each right-hand cut word of length $t$, let $k$ be the largest
positive integer such that both $10^k$ and $01^k$ occur, or set $k=0$
if no such integer exists. If $k<4$, at least one of $10^4$ and $01^4$
is absent. Lemma~\ref{lem:tm_avoidance} and a union bound show that
these words number at most
\[
4\,2^t e^{-c_1t},\qquad c_1=c_0/8.
\]

Now fix $k\ge4$. Both symbols occur at least $k$ times, so $k\le t/2$.
By \eqref{eq:tm_prefix_localization}, at most $C_{\mathrm{p}}$
length-$k$ prefixes are possible. The maximality of $k$ implies that
at least one of $10^{k+1}$ and $01^{k+1}$ is absent from the entire
word, and hence from its suffix of length $t-k$. Applying
Lemma~\ref{lem:tm_avoidance} to the suffix gives the bound
\begin{equation}
\begin{aligned}
4C_{\mathrm{p}}2^{t-k}e^{-c_0(t-k)2^{-k}}
&\le4C_{\mathrm{p}}2^t2^{-k}e^{-c_0t2^{-k}/2}
\end{aligned}
\label{eq:tm_group_bound}
\end{equation}
for this group. Each word determines at most one cut, by
\eqref{eq:tm_candidate}. For $u>0$, the dyadic estimate
\begin{equation}
\begin{aligned}
\sum_{k\ge0}2^{-k}e^{-u2^{-k}}
&\le2\sum_{k\ge0}\int_{2^{-k-1}}^{2^{-k}}e^{-ux}\,dx\\
&=2\int_0^1e^{-ux}\,dx\le\frac2u
\end{aligned}
\label{eq:tm_dyadic_sum}
\end{equation}
therefore implies, for an absolute constant $C_2$,
\begin{equation}
\Delta_t(q,h_0)
\le4\,2^t e^{-c_1t}+\frac{16C_{\mathrm{p}}}{c_0}\frac{2^t}{t}
\le C_2\frac{2^t}{t}.
\label{eq:tm_increment_upper}
\end{equation}
The first term is absorbed because $t e^{-c_1t}$ is bounded.

Finally,
\[
P_T(q,h_0)=1+\sum_{t=1}^T\Delta_t(q,h_0)
\le1+C_2\sum_{t=1}^T\frac{2^t}{t}.
\]
Split the last sum at $\lfloor T/2\rfloor$. The first part is
$O(2^{T/2})$; in the second part, $1/t\le2/T$, and summing the
geometric series gives $O(2^T/T)$. Since
$2^{T/2}=O(2^T/T)$, the desired upper bound follows.
All constants are independent of $q$ and $h_0$. Combining this result
with \eqref{eq:tm_lif_upper} and \eqref{eq:tm_zero_lower} yields an
absolute constant $C>0$ such that
\begin{equation}
\frac{2^{T-1}}{T}
\le P_T(2,0)
\le P_{\mathrm{TM}}(T)
\le C\frac{2^T}{T}
\qquad(T\ge1).
\label{eq:tm_tight_bound}
\end{equation}
This proves the TM-LIF part of Theorem~\ref{thm:tm_capacity},
including attainment of the asymptotic order at zero initialization.

\begin{table*}[t]
\small
\centering
\setlength{\tabcolsep}{12pt}

\begin{tabular}{lccc}
\toprule
Component & LIF & TM-LIF & LIF / TM-LIF \\
\midrule
Compute (synaptic AC) & 578.30 & 252.29 & $2.29\times$ \\
Memory (weight, spike I/O, state) & 3293.58 & 1481.94 & $2.22\times$ \\
Neuron update (cmp + sub) & 14.40 & 14.40 & $1.00\times$ \\
\midrule
Total & 3886.29 & 1748.63 & $\mathbf{2.22\times}$ \\
\bottomrule
\end{tabular}
\caption{Iso-latency neuron-level energy (nJ) at $T{=}8$ for a population of $N{=}1000$ neurons with downstream fan-out $F{=}256$.}
\label{tab:appendix_lava_isolatency}
\end{table*}

\subsection{Layer-Level Expressivity}
\label{app:tm_layer}

To connect single-neuron expressivity to network representations, we examine how multiple neurons jointly partition a shared input space.

Consider a layer of $m\ge1$ neurons receiving the same static input
$x\in\mathbb R^d$, where $d\ge1$, through independently chosen affine
projections. A joint activation region consists of inputs producing
the same $m$ complete spike histories and has nonempty interior.
Write $R_{\mathrm{TM}}(T;m,d)$ and $R_{\mathrm{LIF}}(T;m,d)$ for the
maximum numbers of these regions. Set $r=\min(m,d)$.

\begin{proposition}
\label{prop:tm_layer}
Under the parameter ranges of Theorem~\ref{thm:tm_capacity},
\begin{equation}
R_{\mathrm{TM}}(T;m,d)
=\sum_{j=0}^{r}\binom mj\bigl(P_{\mathrm{TM}}(T)-1\bigr)^j,
\label{eq:tm_layer_exact}
\end{equation}
and
\begin{equation}
R_{\mathrm{LIF}}(T;m,d)
\le\sum_{j=0}^{r}\binom mj\left(\frac{T(T+1)}2\right)^j.
\label{eq:tm_layer_lif}
\end{equation}
Consequently, for fixed $m,d$,
\begin{equation}
\begin{aligned}
R_{\mathrm{TM}}(T;m,d)&=\Theta\!\left((2^T/T)^r\right),\\
R_{\mathrm{LIF}}(T;m,d)&=O(T^{2r}).
\end{aligned}
\label{eq:tm_layer_orders}
\end{equation}
The TM-LIF order is already attainable with $\beta=1$ and zero
initial potentials for all neurons.
\end{proposition}

\begin{proof}
A neuron with $M$ scalar intervals induces $M-1$ parallel hyperplanes
in the input space. Let $\mathcal R(m,d;K)$ be the maximum number of
full-dimensional cells formed by $m$ families, each with at most $K$
parallel hyperplanes. Adding the last family gives
\[
\mathcal R(m,d;K)
\le\mathcal R(m-1,d;K)+K\mathcal R(m-1,d-1;K).
\]
Indeed, each new hyperplane is partitioned by the previous families
into at most $\mathcal R(m-1,d-1;K)$ cells, each of which can split
one existing cell. With the boundary conditions
$\mathcal R(0,d;K)=\mathcal R(m,0;K)=1$, induction gives
\begin{equation}
\mathcal R(m,d;K)\le\sum_{j=0}^{\min(m,d)}\binom mj K^j.
\label{eq:tm_arrangement}
\end{equation}
Taking $K=P_{\mathrm{TM}}(T)-1$ proves the TM-LIF upper bound,
and $K=T(T+1)/2$ proves \eqref{eq:tm_layer_lif}.

For attainment, choose a scalar TM-LIF parameter pair attaining
$P_{\mathrm{TM}}(T)$, and use it in all $m$ neurons. Let its distinct
scalar boundaries be $c_1,\ldots,c_K$. The induced hyperplanes are
\[
\langle w_j,x\rangle+b_j=V_{\mathrm{th}}c_\ell,
\qquad 1\le j\le m,\quad1\le\ell\le K.
\]
Choose the normals so that every collection of at most $d$ normals
from different families is linearly independent. Choose the biases
so that no $d+1$ hyperplanes from different families intersect.
Such biases exist: each prohibited intersection imposes a proper
affine constraint on the biases, and only finitely many choices of
families and boundaries occur. The families are therefore in general
position subject to their internal parallelism. Each insertion then
attains equality in the recurrence above, proving
\eqref{eq:tm_layer_exact}.

A joint history is the intersection of one scalar interval preimage
per neuron. Its nonempty interior is exactly an arrangement cell,
so the cell count equals the activation-region count. Substitution of
$P_{\mathrm{TM}}(T)=\Theta(2^T/T)$ gives
\eqref{eq:tm_layer_orders}. Finally, repeating the same construction
with $q=2$, $h_0=0$, and $K=P_T(2,0)-1$ gives the same asymptotic
order by \eqref{eq:tm_tight_bound}.
\end{proof}

\paragraph{Propagation through deeper layers.}
In a deterministic feedforward network whose later layers receive
input only through upstream spikes, the first-layer joint history
fixes all subsequent histories. Hence later layers cannot subdivide
these input regions. If each later spiking layer has at least $m$
channels and its decay can be chosen independently, set $\beta=0$,
$V_{\mathrm{th}}=1$, zero biases, and weight $2$ on each of $m$
corresponding channels, with all other weights zero. Then
\eqref{eq:tm_normalized} gives $s^{\ell}_{j,t}=s^{\ell-1}_{j,t}$,
so each layer copies the histories exactly. The scalar readout
\[
y=\sum_{j=1}^{m}2^{(j-1)T}\sum_{t=1}^{T}2^{T-t}s^L_{j,t}
\]
assigns a distinct integer to every joint history. It is a linear
temporal and spatial decoder of the form in
\citetapp[Definition~2.2]{nguyen2025time}. Under these conditions,
\eqref{eq:tm_layer_exact} is also attainable as the number of
output constant regions with nonempty interior.

Thus, at fixed layer width and input dimension, TM-LIF retains exponential partition growth versus LIF's polynomial upper bound, with this capacity preserved by the stated deeper-layer construction.

\section{Energy Consumption Calculation}
\label{appendix:energy}
To estimate energy consumption, we adopt a widely recognized evaluation protocol in the SNN community~\cite{horowitz20141, yao2023sdtv1, yao2024spikedriven, yao2025scaling, luo2024integer}. This protocol ignores specific hardware implementation details and estimates the theoretical energy consumption of a given model, thus facilitating the quantitative energy evaluation across different SNN and ANN algorithms.

Under this protocol, the energy consumption of ANN is calculated as:
\begin{equation}
\label{eq:e_ann}
    E_{ANN} = FL \cdot E_{\mathrm{MAC}}
\end{equation}

where $FL$ denotes the total floating-point operations (FLOPs) required by the network and $E_{\mathrm{MAC}} = 4.6\mathrm{pJ}$ represents the energy cost of a single Multiply-and-Accumulate (MAC) operation in 45\,nm technology~\cite{horowitz20141}.

In contrast, the energy consumption of the $n$-th layer in SNN is given by:
\begin{equation}
\label{eq:e_snn}
    E_{SNN} = FL_n \cdot E_{\mathrm{AC}} \cdot fr_n \cdot T
\end{equation}

where $FL_n$ is the number of FLOPs in the $n$-th layer, $fr_n$ is the average firing rate of that layer, $E_{\mathrm{AC}} = 0.9\,\mathrm{pJ}$ denotes the energy cost of an Accumulate (AC) operation in 45\,nm technology~\cite{horowitz20141}, and $T$ is the timestep count. The overall energy consumption of the SNN is obtained by summing the energy consumption across all layers.

To support Eq.~\ref{eq:e_ann} and Eq.~\ref{eq:e_snn}, the FLOPs for used layers are defined as follows. For a convolutional layer, the FLOPs are calculated as:
\begin{equation}
\label{eq:fl_conv}
    FL_{\mathrm{Conv}} = k^2 \cdot h_{\mathrm{out}} \cdot w_{\mathrm{out}} \cdot c_{\mathrm{in}} \cdot c_{\mathrm{out}}\ /\ g,
\end{equation}
where $k$ is the kernel size, $(h_{\mathrm{out}}, w_{\mathrm{out}})$ denotes the height and width of the output feature map, $c_{\mathrm{in}}$ and $c_{\mathrm{out}}$ represent the number of input and output channels respectively, and \(g\) represents the number of groups in grouped convolution.

Similarly, the FLOPs for a linear layer are computed as:
\begin{equation}
\label{eq:fl_mlp}
    FL_{\mathrm{Linear}} = d_{\mathrm{in}} \cdot d_{\mathrm{out}},
\end{equation}
where $d_{\mathrm{in}}$ and $d_{\mathrm{out}}$ are the input and output dimensions of the linear layer, respectively.

\section{Verilog Implementation of TM-LIF Neuron}
\label{appendix:verilog}
Given that the complete Verilog code is excessively lengthy, we present a pseudocode version of the TM-LIF neuron's Verilog implementation below for brevity and readability.

\vspace{0.5em}

\begin{figure*}
\label{code:verilog}
\caption*{\large\textbf{TM-LIF Neuron, Verilog Pseudocode.}}
\begin{center}
\begin{mdframed}[linewidth=1pt,
                 innerleftmargin=5pt, innerrightmargin=5pt,
                 innerbottommargin=5pt, innertopmargin=5pt,
                 skipabove=10pt, skipbelow=10pt, userdefinedwidth=0.95\linewidth,leftmargin=0.3cm]
\begin{lstlisting}[language=Verilog, basicstyle=\ttfamily\small, keywordstyle=\color{magenta}\bfseries, commentstyle=\color{teal}, showstringspaces=false]
Neuron TM-LIF {
    // Constants
    T = 8                           // Time steps
    FRAC_BITS = 8                   // Fixed-point fractional bits
    WEIGHTS = [32768, 16384, 8192, 4096, 2048, 1024, 512, 256]
    // Fixed-point weights: [128, 64, 32, 16, 8, 4, 2, 1]
    INIT_V = 128                     // Initial voltage: 0.5 in fixed-point

    // State machine states
    IDLE = 0, LOAD_INPUT = 1, ACCUMULATE = 2,
    GENERATE_SPIKES = 3, UPDATE_VOLTAGE = 4, OUTPUT = 5

    // Internal registers
    state = IDLE
    v = 0                            // Membrane potential (16-bit signed)
    x_seq[8] = {0}                   // Input sequence buffer
    y_seq[8] = {0}                   // Output spike sequence
    t_counter = 0                    // Time step counter (0-7)
    current_weight = 0               // Current weight to subtract

    // Main state machine (triggered by clock rising edge)
    on clock_posedge:
        if reset:
            reset_all_registers()
        else:
            switch state:
                case IDLE:
                    if x_valid:
                        x_seq[0] = x_data      // Load first input immediately
                        v = INIT_V             // Initialize membrane potential
                        t_counter = 1
                        state = LOAD_INPUT

                case LOAD_INPUT:
                    if x_valid and t_counter < 8:
                        x_seq[t_counter] = x_data
                        t_counter = t_counter + 1
                    elif t_counter >= 8:
                        t_counter = 0
                        state = ACCUMULATE

                case ACCUMULATE:
                    if t_counter < 8:
                        // Weighted accumulation using bit shifts
                        switch t_counter:
                            case 0: v = v + (x_seq[0] << 7)  // x * 128
                            case 1: v = v + (x_seq[1] << 6)  // x * 64
                            case 2: v = v + (x_seq[2] << 5)  // x * 32
                            case 3: v = v + (x_seq[3] << 4)  // x * 16
                            case 4: v = v + (x_seq[4] << 3)  // x * 8
                            case 5: v = v + (x_seq[5] << 2)  // x * 4
                            case 6: v = v + (x_seq[6] << 1)  // x * 2
                            case 7: v = v + x_seq[7]         // x * 1
\end{lstlisting}
\end{mdframed}
\end{center}
\end{figure*}

\begin{figure*}
\begin{center}
\begin{mdframed}[linewidth=1pt,
                 innerleftmargin=5pt, innerrightmargin=5pt,
                 innerbottommargin=5pt, innertopmargin=5pt,
                 skipabove=10pt, skipbelow=10pt, userdefinedwidth=0.95\linewidth,leftmargin=0.3cm]
\begin{lstlisting}[language=Verilog, basicstyle=\ttfamily\small, keywordstyle=\color{magenta}\bfseries, commentstyle=\color{teal}, showstringspaces=false]
                        t_counter = t_counter + 1
                    else:
                        t_counter = 0
                        state = GENERATE_SPIKES
                case GENERATE_SPIKES:
                    if t_counter < 8:
                        // Generate spike and record weight
                        if v >= WEIGHTS[t_counter]:
                            y_seq[t_counter] = 1
                            current_weight = WEIGHTS[t_counter]
                        else:
                            y_seq[t_counter] = 0
                            current_weight = 0
                        state = UPDATE_VOLTAGE
                    else:
                        t_counter = 0
                        state = OUTPUT

                case UPDATE_VOLTAGE:
                    v = v - current_weight     // Update membrane potential
                    t_counter = t_counter + 1
                    if t_counter >= 8:
                        t_counter = 0
                        state = OUTPUT
                    else:
                        state = GENERATE_SPIKES

                case OUTPUT:
                    if t_counter < 8:
                        y_data = y_seq[t_counter]  // Output current spike
                        y_valid = 1                // Assert output valid
                        t_counter = t_counter + 1
                    else:
                        y_valid = 0               // Deassert output valid
                        state = IDLE              // Return to idle state
}
\end{lstlisting}
\end{mdframed}
\end{center}
\end{figure*}

\section{Lava Simulation and Neuron-Level Energy Analysis}
\label{appendix:lava}

The Verilog implementation of Appendix~\ref{appendix:verilog} shows that the TM-LIF neuron can be realised with adder-only digital logic. To further validate hardware compatibility at the neuromorphic-software-stack level, we implement TM-LIF as a native process in Intel's official Loihi SDK Lava, verify functional correctness, and quantify its neuron-level energy against a LIF baseline.

\subsection{Implementation as a Loihi-Native Process}

We implement TM-LIF as a spiking-neuron process in Lava, Intel's official programming framework for Loihi \cite{davies2018loihi}. Specifically, the neuron is defined as a Lava \texttt{AbstractProcess} and bound to a \texttt{PyLoihiProcessModel} under the \texttt{LoihiProtocol}. The neuron first initializes its membrane potential and then, at each timestep, performs a programmable threshold comparison followed by a subtractive reset, all realized using Loihi-native primitives. Because the process model requires neither multiply-add operations nor non-spiking operators, TM-LIF can be deployed through the standard Lava software stack targeting Loihi 2, thereby complementing the Verilog-level implementation evidence.

\subsection{Functional Correctness}

When simulated using \texttt{Loihi2SimCfg} for $T$ steps via \texttt{RunSteps(num\_steps=T)}, the neuron exactly matches the PyTorch reference outputs. For $T=8$, this equivalence holds across the full input range $D \in [0,255]$, with the decoded value $\sum_{t=1}^{T} s_t \cdot 2^{T-t}$ equal to $\mathrm{round}(D)$.

\subsection{Neuron-Level Energy Against a LIF Baseline}

Extending the 45\,nm protocol of Appendix~\ref{appendix:energy} with 32-bit SRAM read/write costs (5\,pJ each) and per-step neuron-model operations (0.9\,pJ per compare or subtract), we compare TM-LIF against a rate-coding LIF baseline with soft reset, leak-free integration ($\beta{=}1$), and lossless output. All accounting is symmetric between the two neurons; the only quantities that differ are the time window $T$ and the total spike count. A population of $N{=}1000$ with downstream fan-out $F{=}256$ is used throughout.

\textbf{Iso-latency comparison.} At the same time window, TM-LIF reduces total neuron-level energy by $2.22\times$ at $T{=}8$ and $1.61\times$ at $T{=}4$, while representing $2^T$ distinct levels against LIF's $T{+}1$ (providing approximately $28\times$ greater representational resolution at $T{=}8$). Table~\ref{tab:appendix_lava_isolatency} shows the component breakdown at $T{=}8$.

\textbf{Interpretation.} Representing an integer $D$ costs LIF $D$ unary spikes but TM-LIF only $\mathrm{popcount}(D) \leq D$ binary spikes. Every saved spike eliminates both a synaptic accumulate and its associated 32-bit weight read, which are the two dominant per-spike terms. Moreover, within the same $T$ timesteps, TM-LIF represents $2^T$ distinct levels, whereas count-coding LIF represents only $T{+}1$. Because TM-LIF never emits more spikes than LIF and matches it on all remaining terms, it is no worse than LIF on every accounted quantity and strictly cheaper on the spike-driven ones.

\section{Further Discussion on Dual-Stream Spiking Attention}
\label{appendix:attention}
We present a comprehensive analysis of the proposed DSSA module, including its structural decomposition, computational complexity, and empirical efficiency.

Given the input spike map $X \in \{0,1\}^{N \times D}$, the spike-based Query and Value are computed as:
\begin{equation}
\begin{split}
Q &= \text{TM}(\text{BN}(X W_Q)) \\
\quad V &= \text{TM}(\text{BN}(X W_V)),
\end{split}
\end{equation}
where \(\text{TM}(\cdot)\) denotes the TM-LIF spiking neuron. Based on these representations, we construct a global-local attention mechanism formulated as:
\begin{equation}
\begin{split}
Attn &= \underbrace{\text{MLP}\left(\text{TM}\left(\sum\nolimits_{c} Q\right)\right)}_{\textit{GlobalMixer}} +
\underbrace{\text{DepthWiseConv}(Q)}_{\textit{LocalAmplifier}} \\
X' &= \text{TM}(Attn) \odot V,
\end{split}
\end{equation}
where \(\odot\) denotes element-wise multiplication.

\textit{GlobalMixer} sums \(Q\) over spatial tokens to capture global context at a cost of \(O(ND)\). TM-LIF encodes this sum as a compact binary representation \(H \in \mathbb{R}^{1 \times D}\). The resulting vector \(H\) is subsequently passed through a two-layer bottleneck MLP:
\begin{equation}\small
Attn_{\text{GM}} = \mathrm{Linear}_{D//r \rightarrow D}\left(\mathrm{TM}\left(\mathrm{BN}\left(\mathrm{Linear}_{D \rightarrow D//r}(H)\right)\right)\right),
\end{equation}
where \(r\) is the hidden dimension reduction ratio. Here, \(\mathrm{Linear}_{A \rightarrow B}\) denotes a linear transformation from dimension \(A\) to \(B\). The overall complexity of the MLP is \(O(D^2//r)\). In our experiments, with \(r = D//2\), this complexity can be approximated as \(O(ND)\), as \(D^2//r = 2D\) is significantly smaller than \(ND\).

The \textit{LocalAmplifier} component performs depthwise convolution across channels, extracting local spatial features in a channel-wise manner. This operation also incurs a computational complexity of \(O(ND)\), and produces an output \(Attn_{\text{LA}} \in \mathbb{R}^{N \times D}\).

Finally, the broadcasted global attention \(Attn_{\text{GM}}\) is combined with the local attention \(Attn_{\text{LA}}\) via element-wise addition to yield the final attention map \(Attn\), leading to a complexity of \(O(ND)\). This map is then applied to modulate the binary tensor \(V\) through element-wise multiplication, which can be regarded as mask operations without energy cost.

In summary, the proposed attention mechanism achieves a total computational complexity of $\boldsymbol{O(ND)}$, attributed to its lightweight architectural design and the elimination of costly matrix multiplications. Additionally, by removing the Key ($K$) branch, the model reduces both computational and parameter overhead, thereby improving efficiency in terms of both computation and memory usage. From a practical standpoint, on the COCO dataset, a single inference of DSSA consumes only \textbf{36\%} of the energy required by SDSA-3~\cite{yao2024spikedriven}, a prevalent attention mechanism in the SNN field with a higher complexity of $O(ND^2)$.

\begin{table*}[t]
\centering
\small

\setlength{\tabcolsep}{10pt}
\begin{tabular}{ccccccc}
\toprule
Setting & \multicolumn{4}{c}{COCO~\citeapp{lin2014microsoft}} & NWPU~\cite{cheng2017remote} & SSDD~\cite{wang2019sar} \\
\cmidrule(lr){2-5}
& S & M & L & X & M & M \\
\midrule
Param (M) & 9.5 & 21.8 & 31.8 & 71.0 & 21.8 & 21.8 \\
Batch size & 128 & 128 & 128 & 64 & 32 & 128 \\
Resolution & \multicolumn{4}{c}{640 $\times$ 640} & 1024 $\times$ 1024 & 640 $\times$ 640 \\
Training epochs & \multicolumn{4}{c}{600} & 300 & 300 \\
Learning rate & \multicolumn{4}{c}{0.01} & 0.0007 & 0.02 \\
Optimizer & \multicolumn{4}{c}{SGD} & AdamW & AdamW \\
Number of GPUs & \multicolumn{4}{c}{8} & 4 & 4 \\
\bottomrule
\end{tabular}
\caption{Training configurations for object detection on the COCO, NWPU, and SSDD datasets.}
\label{tab:detect_config}
\end{table*}

\section{Datasets Details}
\label{appendix:datasets}
\subsection{Object Detection}

We evaluated the proposed SpikeDet model on four object detection datasets, covering conventional, neuromorphic, and remote sensing domains:

\textbf{COCO}: The \emph{Common Objects in Context} (COCO) dataset is a predominant benchmark for object detection, comprising 80 object categories with 118,000 training images and 5,000 validation images. It provides complex scenes with multiple objects, occlusions, and varied scales, serving as a standard for model comparison.

\textbf{Gen1} \cite{de2020large}: The \textit{Gen1} dataset is a large-scale neuromorphic benchmark tailored for object detection. It includes 39 hours of real-world driving data captured by an ATIS event-based camera, offering asynchronous event streams. The dataset provides over 255,000 manually annotated bounding boxes for pedestrians and vehicles, enabling evaluation in event-driven vision settings.

\textbf{NWPU VHR-10} \cite{cheng2017remote}: This dataset contains very high-resolution (VHR) optical remote sensing images across 10 object categories: airplanes, ships, storage tanks, baseball diamonds, tennis courts, basketball courts, ground track fields, harbors, bridges, and vehicles. The challenging imagery includes variations in scale, orientation, and background complexity. In our experiments, we randomly split the dataset into training and validation sets following a 70\%:30\% ratio.

\textbf{SSDD} \cite{wang2019sar}: The \emph{SAR Ship Detection Dataset} (SSDD) focuses on ship detection using Synthetic Aperture Radar (SAR) images. It provides annotated ship instances under various sea states and imaging conditions, making it ideal for assessing detection performance in radar-based scenarios.

\subsection{Image Classification}

\textbf{ImageNet-1K}~\citeapp{deng2009imagenet}: The \emph{ImageNet Large Scale Visual Recognition Challenge} (ILSVRC) 2012 dataset, commonly referred to as ImageNet-1K, contains over 1.2 million training images and 50,000 validation images spanning 1,000 object categories. It is one of the most widely used benchmarks for evaluating large-scale image classification models due to its diversity and scale.

\subsection{Semantic Segmentation}

\textbf{ADE20K} \citeapp{zhou2017scene}: The \emph{ADE20K} dataset is a comprehensive benchmark for semantic segmentation, consisting of over 25,000 images covering a wide range of indoor and outdoor scenes. Each image is densely annotated with pixel-level labels across 150 semantic categories. Its complexity and diversity make it a standard dataset for evaluating scene understanding capabilities.

\section{Experimental Details}
\label{appendix:setup}
\subsection{Object Detection}
Our object detection experiments are conducted on the macro architecture of YOLOv12~\cite{tian2025yolov12}, chosen for its efficiency and built-in attention mechanisms, which provide a strong basis for accurate real-time detection.

To enable spike-driven computation, we make principled modifications aligned with our framework. Specifically, we replace the original activation functions with TM-LIF neurons (Section~\ref{sec:neuron}), allowing the network to perform bio-plausible temporal dynamics. Based on this, we convert key components, such as convolutions and MLPs, into their spiking counterparts to fully support spike-driven computation. Additionally, since the vanilla attention in YOLOv12 depends on floating-point matrix operations and softmax, we substitute it with our lightweight Dual-Stream Spiking Attention module (Section~\ref{sec:attn}), which eliminates QK-based interactions, reduces complexity, and enables efficient global-local feature fusion.

The complete training configurations for object detection across the COCO, NWPU, and SSDD datasets are summarized in Table~\ref{tab:detect_config}. All experiments are conducted on NVIDIA RTX 4090 GPUs. For the COCO dataset, we evaluate four model scales---S (Small), M (Medium), L (Large), and X (Extra Large)---to analyze performance under varying model capacities. For the NWPU and SSDD datasets, we adopt the M (Medium) model to evaluate performance. Data augmentation strategies include horizontal flipping with a probability of 0.5, while vertical flipping is disabled. Mosaic augmentation is applied with full probability, combining four images into one to enrich contextual understanding. Copy-Paste augmentation is employed in conjunction with horizontal flipping to enhance object diversity. Additionally, RandAugment is used as an automated data augmentation method. To increase robustness to occlusion, we apply random erasing with a probability of 0.4.

For the Gen1 dataset, we train the medium-scale (21.8M) SpikeDet model on 2 NVIDIA A100 (80GB) GPUs, mainly adopting the configuration in SpikeYOLO \cite{luo2024integer}. Each training sample consists of a 2.5-second event stream preceding the annotation, divided into 4 slices as input. The model is trained for 50 epochs with a batch size of 160 and a resolution of 320$\times$320, using SGD with an initial learning rate of 0.02 decaying to 0.004. A 10-epoch warmup is applied, with a momentum of 0.8 and a bias learning rate of 0.1. All data augmentation strategies are disabled.

\subsection{Image Classification}

For image classification, we adopt the macro-architecture of E-SpikeFormer~\cite{yao2025scaling}.

We replace the original Spike Firing Approximation strategy in E-SpikeFormer with our proposed TM-LIF neuron, and substitute the Efficient Spike-Driven Self-Attention (E-SDSA) module with our newly designed lightweight Dual-Stream Spiking Attention. The resulting model contains only 7.8M parameters.

The model is trained on the ImageNet-1K~\citeapp{deng2009imagenet} dataset using 8 NVIDIA RTX 4090 GPUs for 300 epochs with a batch size of 256. We adopt the AdamW optimizer with an initial learning rate of 3e-4 and a linear warm-up over the first 5 epochs. Data augmentation techniques include label smoothing, RandAugment, and random erasing. Weight decay and a cosine learning rate decay schedule are also applied during training.

\begin{table}[t]
\small
\centering
\setlength{\tabcolsep}{4pt}

\begin{tabular}{lcccc}
\toprule
Model & $T$ & P (M) & mAP$_{50}$ & mAP$_{50:95}$ \\
\midrule
SpikeDet-S & 4 & 9.5  & 59.9 & 44.2 \\
SpikeDet-S & 5 & 9.5 & 60.0 & 44.1 \\
SpikeDet-S & 6 & 9.5 & 57.6 & 42.1 \\
SpikeDet-S & 8 & 9.5  & 61.0 & 44.9 \\
SpikeDet-S & 10 & 9.5 & 61.2 & 45.4 \\
\midrule
SpikeDet-M & 4 & 21.8 & 65.4 & 48.9 \\
SpikeDet-M & 8 & 21.8 & 65.5 & 49.1 \\
\midrule
SpikeDet-L & 3 & 31.8 & 66.1 & 49.5 \\
SpikeDet-L & 4 & 31.8 & 67.2 & 50.5 \\
SpikeDet-L & 8 & 31.8 & 67.2 & 50.7 \\
\midrule
SpikeDet-X & 4 & 71.0 & 67.6 & 51.0 \\
SpikeDet-X & 8 & 71.0 & 68.3 & 51.9 \\
\bottomrule
\end{tabular}
\caption{SpikeDet performance on COCO val2017 across model scales and time windows $T$.}
\label{tab:appendix_timestep}
\end{table}

\subsection{Semantic Segmentation}

Semantic segmentation experiments are conducted on the ADE20K~\citeapp{zhou2017scene} dataset using an encoder-decoder architecture. The encoder is based on E-SpikeFormer enhanced with our TM-LIF neuron and DSSA, while the decoder adopts a Query-based Feature Pyramid Network (QFPN). The model is initialized with ImageNet-pretrained weights and has 9.3M parameters.

Training is performed for 240k iterations on 8 NVIDIA RTX 4090 GPUs using automatic mixed precision (AMP). Optimization is carried out with the AdamW optimizer, an initial learning rate of 0.001, and a weight decay of 0.005. We apply a linear warm-up for the first 1,500 iterations followed by a polynomial learning rate decay. The input resolution is set to 512 $\times$ 512, and the batch size is 16. The data augmentation pipeline includes random resizing, random cropping, horizontal flipping, and photometric distortion. The segmentation loss is based on cross-entropy.

\section{Effect of the Time Window T}
\label{appendix:timestep}

The default configuration of SpikeDet uses a time window of $T{=}8$. Since reducing $T$ directly decreases the number of spike timesteps and thus inference-time energy, an important question is how much detection accuracy can be retained with fewer timesteps. Table~\ref{tab:appendix_timestep} reports SpikeDet performance on COCO val2017 across model scales and time windows. Specifically, we evaluate $T\in\{4,5,6,8,10\}$ for SpikeDet-S, $T\in\{4,8\}$ for SpikeDet-M and SpikeDet-X, and $T\in\{3,4,8\}$ for SpikeDet-L. Two trends emerge from the reduced-timestep results. First, even at $T{=}3$ or $T{=}4$, all model scales retain the majority of their $T{=}8$ accuracy; for example, SpikeDet-L attains $66.1/49.5$ at $T{=}3$ and $67.2/50.5$ at $T{=}4$, only about one point below the $T{=}8$ result. Second, the accuracy gap closes as the model scales up: SpikeDet-X drops just 0.7 mAP@50 when moving from $T{=}8$ to $T{=}4$. These results indicate that the TM-LIF neuron and DSSA module remain effective under aggressive timestep budgets, supporting deployment in latency- and energy-constrained settings.

\section{Results on Extended Tasks}
\label{appendix:more_task}
\subsection{ImageNet Classification}
We evaluate TM-LIF and DSSA on ImageNet-1K using E-SpikeFormer, scoring a competitive Top-1 accuracy of \textbf{79.7\%}.

\subsection{ADE20K Semantic Segmentation}
We further transfer the ImageNet-pretrained backbone to ADE20K, where the \textbf{9.3M}-parameter model achieves an mIoU of \textbf{42.6\%}.

\newpage

\begin{center}
\footnotesize
\setlength{\tabcolsep}{1.5pt}

\begin{tabular}{l>{\raggedright\arraybackslash}p{0.49\columnwidth}ll}
    \toprule
    Type & Model & Param(M) & Acc(\%) \\
    \midrule
    \multirow{3}{*}{ANN}
        & FastViT~\citeapp{vasu2023fastvit} & 6.8 & 79.1 \\
        & ResNet-50~\citeapp{li2021boosting} & 25.6 & 79.4 \\
        & GTP-DeiT~\citeapp{xu2024gtp} & 86.0 & 79.5 \\
    \cmidrule(lr){1-4}
    \multirow{6}{*}{ANN2SNN}
        & FAST-SNN~\citeapp{hu2023fast} & 138.4 & 73.0 \\
        & Optimal~\citeapp{bu2021optimal} & 138.4 & 74.3 \\
        & Two-stage~\citeapp{10361844} & 138.4 & 74.9 \\
        & TPP SNN~\citeapp{bojkovic2025temporal} & 22.0 & 77.8 \\
        & MST~\citeapp{wang2023masked} & 28.5 & 78.5 \\
        & ECMT~\citeapp{huang2024towards} & 86 & 79.4 \\
    \cmidrule(lr){1-4}
    \multirow{15}{*}{\shortstack{Directly\\\\Trained\\\\SNN}}
        & QP-SNNs~\citeapp{wei2025qp} & 13.3 & 61.4 \\
        & TET-ResNet~\citeapp{deng2022temporal} & 21.8 & 68.0 \\
        & SEW-ResNet~\citeapp{fang2021deep} & 60.2 & 69.2 \\
        & ReverB-SNN~\citeapp{guo2025reverb} & 21.8 & 70.9 \\
        & Spikformer~\citeapp{zhou2022spikformer} & 66.3 & 74.8 \\
        & MS-ResNet~\citeapp{hu2021advancing} & 77.3 & 75.3 \\
        & SNN-ViT~\cite{wang2025spiking} & 30.4 & 76.9 \\
        & Att-MS-ResNet~\cite{yao_attention_Pami} & 78.4 & 77.1 \\
        & $\alpha$-SSA-Swin~\cite{xiao2025rethinking} & 31.8 & 77.9 \\
        & STAtten(SDT)~\citeapp{lee2024spiking} & 66.34 & 78.1 \\
        & E-Spikeformer~\cite{yao2025scaling} & 10.0 & 78.5 \\
        & SpikingResformer~\citeapp{shi2024spikingresformer} & 60.4 & 78.7 \\
        & SpikformerV2~\citeapp{zhou2024spikformer} & 29.11 & 78.8 \\
        & QKFormer~\cite{zhou2024qkformer} & 16.47 & 78.8 \\
        & \textbf{Ours} & 7.8 & \textbf{79.7} \\
    \bottomrule
\end{tabular}
\captionof{table}{Performance of classification on ImageNet.}
\label{tab:imagenet}
\end{center}

\vspace{6pt}

\begin{center}
\footnotesize
\setlength{\tabcolsep}{1.5pt}

\begin{tabular}{llll}
    \toprule
    Type & Model & Param(M) & mIoU(\%) \\
    \midrule
    \multirow{3}{*}{ANN}
        & ResNet-18~\citeapp{yu2022metaformer} & 15.5 & 32.9 \\
        & PVT-Tiny~\citeapp{wang2021pyramid} & 17.0 & 35.7 \\
        & PVT-Small~\citeapp{wang2021pyramid} & 28.2 & 39.8 \\
    \midrule
    \multirow{5}{*}{SNN}
        & PSSD~\citeapp{wang2024pssd} & - & 29.1 \\
        & Meta-SpikeFormer~\cite{yao2024spikedriven} & 59.8 & 35.3 \\
        & QSD-Transformer~\cite{qiu2025quantized} & 9.6 & 40.5 \\
        & E-Spikeformer~\cite{yao2025scaling} & 11.0 & 41.4 \\
        & \textbf{Ours} & 9.3 & \textbf{42.6} \\
    \bottomrule
\end{tabular}
\captionof{table}{Semantic segmentation results on ADE20K.}
\label{tab:ade20k}
\end{center}

\section{Limitation}
\label{appendix:limit}
Due to limited resources, we leave the application of our method to language models and other domains for future work. Larger-scale Lava simulations and end-to-end hardware energy measurements also remain future work. While currently deployed on GPUs, our method is expected to offer greater benefits on neuromorphic hardware.

\clearpage

\raggedbottom
\bibliographystyleapp{aaai2027}
\bibliographyapp{aaai2027app}

\end{document}